\documentclass[times,review,10pt]{elsarticle}
\usepackage{amsmath}
\usepackage{amssymb}
\usepackage{bm}  
\usepackage{xcolor}
\usepackage{hyperref}  
\usepackage{caption}  
\usepackage{subcaption}  
\usepackage{booktabs}  
\usepackage{multirow}  
\usepackage{makecell}  
\usepackage{array}  
\usepackage{color}  
\usepackage{rotating}  
\usepackage{algorithm}
\usepackage{algorithmic}
\usepackage{tikz}  
\usepackage{tabularx}  
\usepackage{fontawesome5}  
\usepackage{lipsum}  
\usepackage{bbding}  
\usepackage{nicematrix}  
\usepackage{ulem}  
\journal{Pattern Recognition}

\begin{document}
\begin{frontmatter}



\title{U3M: Unbiased Multiscale Modal Fusion Model for Multimodal Semantic Segmentation}

\author[1,2]{Bingyu Li}
\ead{libingyu0205@163.com}

\author[2,3]{Da Zhang}
\ead{dazhang@mail.nwpu.edu.cn}

\author[2]{Zhiyuan Zhao}
\ead{tuzixini@163.com}

\author[2,3]{Junyu Gao}
\ead{gjy3035@gmail.com}

\author[2]{Xuelong Li\corref{cor1}}
\ead{xuelong\_li@ieee.org}

\cortext[cor1]{Corresponding author.}

\address[1]{Department of Electronic Engineering and Information Science, University of Science and Technology of China, He Fei 230026, P. R. China}
\address[2]{Institute of Artificial Intelligence (TeleAI), China Telecom, P. R. China}
\address[3]{School of Artificial Intelligence, OPtics and ElectroNics (iOPEN), Northwestern Polytechnical University, Xi’an 710072, China}

\begin{abstract} 
Multimodal Semantic Segmentation is a pivotal component of the transportation system and typically surpasses unimodal methods by utilizing rich information sets from various sources.
Current models frequently adopt modality-specific frameworks that are inherently biased toward certain modalities.
Although these biases might be advantageous in specific situations, they generally limit the adaptability of the models across different multimodal contexts, thereby potentially impairing performance.
To address this issue, we leverage the inherent capabilities of the model itself to discover the optimal equilibrium in multimodal fusion and introduce U3M: An \underline{U}nbiased \underline{M}ultiscale \underline{M}odal Fusion \underline{M}odel for Multimodal Semantic Segmentation.   
Specifically, this method involves an unbiased integration of multimodal visual data. Additionally, we employ feature fusion at multiple scales to ensure the effective extraction and integration of both global and local features.   
Experimental results demonstrate that our approach achieves superior performance across multiple datasets, verifying its efficacy in enhancing the robustness and versatility of semantic segmentation in diverse settings.
Our code is available at \url{https://github.com/LiBingyu01/U3M-multimodal-semantic-segmentation}.
\end{abstract}


\end{frontmatter}

\section{Introduction}
\begin{figure}
\centering
\includegraphics[width=0.8\linewidth]{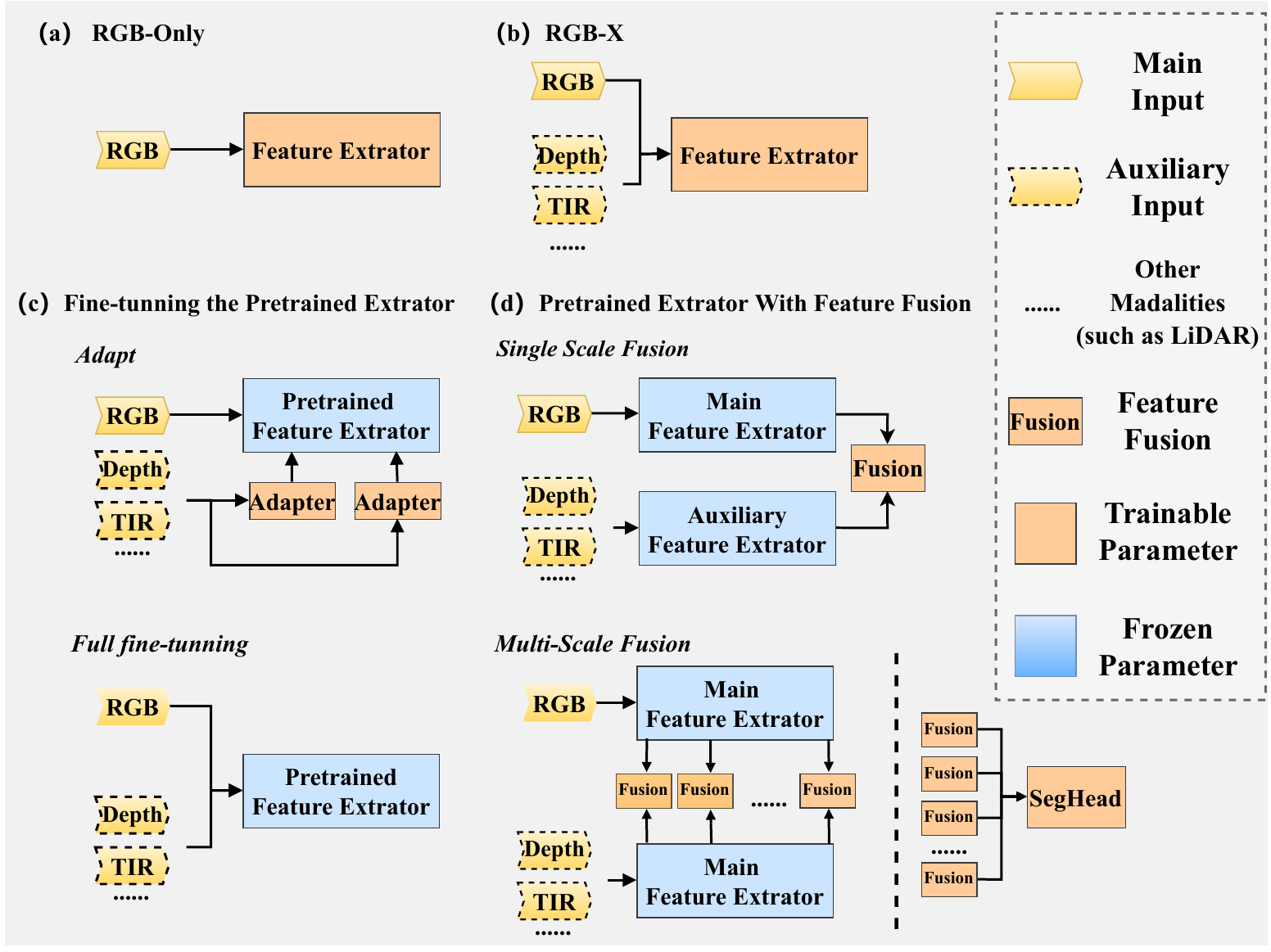}
\caption{The Evolution of Multimodal Semantic Segmentation Model Architectures. (a) Training a feature extractor using only RGB images. (b) Sharing a trainable feature extractor between RGB images and other modalities. (c) Up: Sharing a fine-tunable pre-trained feature extractor between RGB images and other modalities. Down: Fine-tuning adapters for different modalities with one frozen feature extractor. (d) Up: Single-scale feature fusion within the model. Down: Multiscale feature fusion.}
\label{fig:TU1}
\vspace{-10pt}
\end{figure}

Semantic segmentation \cite{chen2017deeplab} is a crucial task within the field of computer vision, with applications spanning various domains such as scene understanding \cite{liao2022kitti}, autonomous driving \cite{fu2019dual}, etc. 
RGB-based semantic segmentation (depicted Fig. \ref{fig:TU1}(a)), serving as a foundational task, is suitable for the analysis of most scenes and has been extensively explored by the research community, yielding many impressive works and experimental results \cite{long2015fully}. 
However, employing only RGB channels to segment certain complex and special scenes presents challenges, particularly where RGB information is elusive \cite{zhang2023cmx}. 
In contrast to RGB cameras, which depend on visible light and often falter in darkness, thermal infrared (TIR) sensors directly detect heat emissions from objects, offering substantial contrast in the absence of light \cite{liu2023multi}. Additionally, other modalities such as depth and LiDAR can also provide additional visual semantic information and are increasingly being integrated into semantic segmentation efforts, as illustrated in Fig. \ref{fig:TU1}(b).

In the context of multimodal semantic segmentation, multimodal feature extraction, serving as the foundation for downstream tasks, has been extensively explored in numerous studies \cite{chen2017deeplab, long2015fully}. Although these models have demonstrated exceptional performance in certain scenarios and datasets, they are typically trained from scratch on specific small-scale datasets, the limited number of images and scenes in multimodal visual training datasets leads to poor generalization across different scenes and data, not to mention better feature extraction capabilities.

In contrast to aforementioned models trained from scratch, recent pretrained models, mostly based on Convolutional Neural Network (CNN) \cite{he2016deep} and Transformer\cite{vaswani2017attention}, have shown strong performance on downstream tasks by building models with large-scale parameters and pretraining on vast amounts of visual images. The rise of large-scale visual pretraining models has led to a series of studies exploring those applications in semantic segmentation. For instance, a large-scale pretrained convolutional neural network\cite{he2016deep}, demonstrated excellent semantic segmentation capabilities and performance by pretraining on ImageNet. Building on this well-established pretrained model, \cite{hu2019acnet} introduced ACNet, which refines feature extraction through asymmetric convolution blocks, enhancing network accuracy and robustness. Compared with CNN-based pretrained models, Transformers offer a larger receptive field \cite{vaswani2017attention} and stronger global modeling capabilities. Recent research \cite{liu2021swin} using plain vision Transformers for information extraction struggles with multiscale semantic information. To address this, Transformers with moving and multiscale windows have been explored \cite{dong2022cswin}. Multiscale information extractors have proven more practical. To balance speed and accuracy, we use the hierarchical multiscale vision Transformer Segformer \cite{xie2021segformer} as the modal information extractor.

Although extracted by large-scale pretrained models with strong visual information extraction capabilities, visual multimodal semantic information still presents some domain gaps. To bridge this, novel fine-tuning strategies using prompting techniques have been proposed \cite{he2024prompting}, efficiently adapting pretrained models to multimodal modes with minimal updates. Another approach involves using pretrained models as modality extractors, followed by fine-tuning with limited multimodal data, as shown in Fig. \ref{fig:TU1}(c). However, this often leads to catastrophic forgetting. Therefore, designing an additional feature fusion module is receiving increasing attention. For example, \cite{fu2019dual} designed an additional dual attention network to complement the pretrained feature extractor at the only low-resolution feature map (Fig. \ref{fig:TU1}(d)), which does not affect the original pretrained model. However, using single-scale information presents problems such as weak local spatial information and low input resolution. To address these issues, FuseNet \cite{hazirbas2017fusenet} integrates multiscale RGB-Depth multimodal features at every encoder stage, effectively improving performance on the SUN RGB-D benchmark. Similarly, CACFNet \cite{zhou2023cacfnet} incorporates a cross-modal attention fusion module that extracts multiscale RGB-thermal information. Besides, lots of extensive research \cite{zhang2023delivering, kaykobad2023multimodal} have demonstrated multiscale modal fusion modules (as shown in Fig. \ref{fig:TU1}(d)) enhance the adaptive integration of multimodal. 

\begin{figure}
\centering
\includegraphics[width=\linewidth]{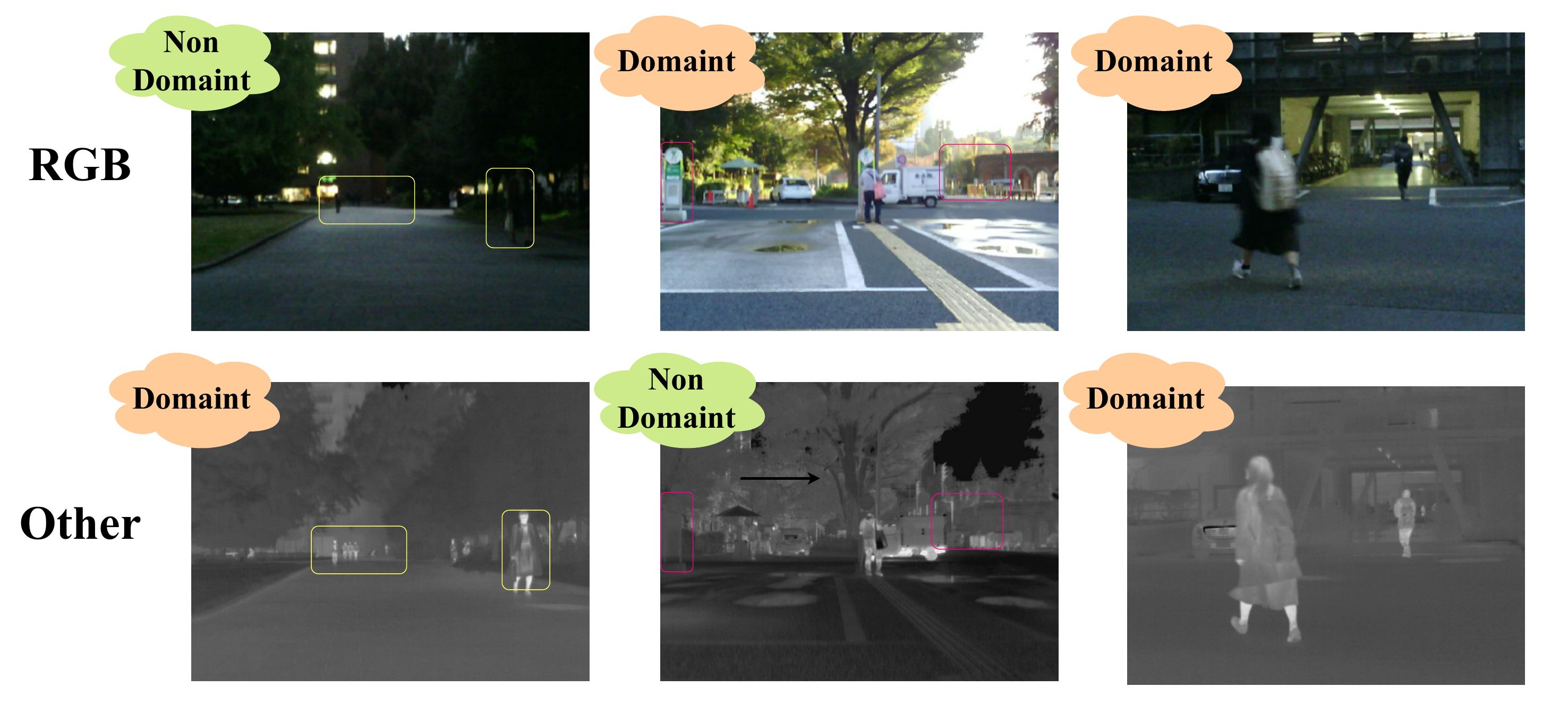}
\caption{The dynamic dominant correlation of multimodal data in different scenes.}
\label{fig:TU2}
\vspace{-10pt}
\end{figure}

\begin{figure*}
\centering
\includegraphics[width=\linewidth]{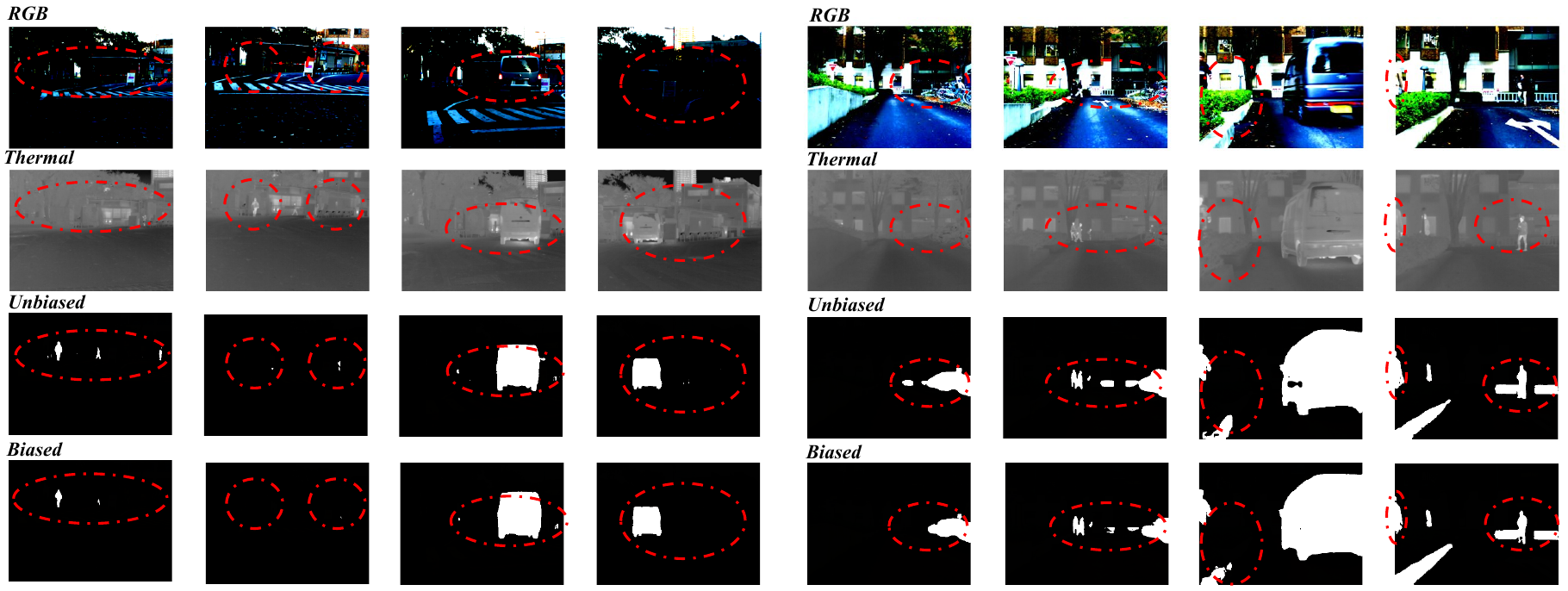}
\caption{Some Specific Examples that Illustrate How the Modality Bias Impact Prerformance.}
\label{fig:fig_unbiased_c_biased_all}
\vspace{-10pt}
\end{figure*}

Despite the excellent results achieved by existing work, particularly \cite{zhang2023cmx, kaykobad2023multimodal}, most of the multimodal fusions discussed above, notably CMNEXT \cite{zhang2023delivering}, exhibit some modality bias. Specifically, these methods typically prioritize one modality as dominant and treat others as auxiliary (generally in the format of RGB+Xs) \cite{cao2024bi}. However, in autonomous driving, modality bias toward RGB data can lead to unreliable performance during low-light or foggy conditions, where depth or thermal imaging would be more informative. Similarly, in medical imaging, a bias toward MRI scans over CT can result in incomplete diagnostic insights, as each modality provides unique information crucial for comprehensive analysis. These biases restrict the model's adaptability and its ability to leverage the strengths of each modality, particularly in complex settings. However, these aforementioned approaches overlook the dynamic dominant correlation within multimodal data \cite{cao2024bi}, which hampers the ability to fully utilize complementary multimodal information in complex scenarios (as illustrated in Fig.\ref{fig:TU2}), thus limiting performance.
Such limitations hold significant implications for real-world applications. Addressing these biases and fostering a balanced use of multimodal data would thus substantially enhance the applicability and reliability of multimodal fusion in these fields. We also present representative cases to demonstrate the impact of modality bias on segmentation performance as shown in Fig. \ref{fig:fig_unbiased_c_biased_all}.

\begin{table}[ht]
\centering
\small
\caption{Summary of models and their key characteristics in multimodal feature fusion.}
\label{tab:model_summary}
\begin{tabular}{ll}
\hline
\textbf{Model} & \textbf{Characteristics} \\
\hline
ACNet \cite{hu2019acnet} & Uses asymmetric convolution blocks. \\
Segformer \cite{xie2021segformer} & Hierarchical multiscale Transformer. \\
GoPT \cite{he2024prompting} & Prompting Techniques, Biased. \\
Dual Attention Network \cite{fu2019dual} & Cross-Attention for Feature Fusion. \\
FuseNet \cite{hazirbas2017fusenet} & Independent Encoder Fusion\\
CMNeXt \cite{zhang2023delivering} & Multiscale Fusion, Biased. \\
MMSFormer \cite{kaykobad2023multimodal} & Multiscale Convolution.\\
\hline
U3M (Ours) & Multiscale Pooling and Convolution, Unbiased \\
\hline
\end{tabular}
\end{table}

To avoid the inherent modal bias in model design and facilitate the fusion of multi-scale modal information, we first introduce an Unbiased Multiscale Modal Fusion Model (U3M) by treating all modalities equitably and performing multiscale fusion, which is different from the existing technology. The characteristics is shown in Table \ref{tab:model_summary} and we compare it with other related model. This strategy enables the model to autonomously generate modal preferences applicable to various segmentation scenarios. Secondly, based on the fusion paradigm, we develop two multiscale fusion modules utilizing multiscale pooling and convolution, which effectively integrate and fuse global and local information across different scales for multimodal information. Finally, the model’s efficacy is validated by outstanding results across multiple datasets. Our contributions are summarized as follows:

\begin{itemize}
    \item We identify a common problem in traditional model designs: modal bias. To solve this, we present an innovative unbiased modal fusion method. By using the model's natural characteristics, our approach allows the model to generate modality-specific preferences automatically. This not only minimizes biases from manual design but also integrates multiple modalities more efficiently and accurately.
    \item We have developed a new multiscale model fusion layer, which combines multiscale convolution and pooling operations smoothly. This distinct design enables the fusion layer to perform multiscale modal fusion effectively during all feature encoding stages. Consequently, the model can better capture and combine information at various scales from different modalities.
    \item We carried out comprehensive experiments on four difficult multimodal semantic segmentation benchmarks, FMB \cite{liu2023multi}, Mcubes \cite{liang2022multimodal} MFNet\cite{ha2017mfnet}, PST900\cite{shivakumar2020pst900}. The results clearly show that our proposed method surpasses existing state-of-the-art methods.
\end{itemize} 

Unlike previous methods that map auxiliary modalities to the RGB space for fusion, which may introduce modality bias, our approach maps different modalities to a unified fusion space. We employ a multiscale strategy to capture and integrate information at various scales, enhancing modality fusion and complementarity.

Overall, the framework of our model is as follows: Chapter \ref{related_works} presents related works, Chapter \ref{method} introduces the U3M model, Chapter \ref{experiments} covers experimental results and visualizations, and Chapter \ref{conclusion_limitation} provides the conclusion and outlook.

\section{Related Works}
\label{related_works}
\subsection{Semantic Segmentation}
Semantic segmentation has advanced significantly, particularly with the introduction of fully convolutional networks (FCNs) that transformed pixel-wise classification \cite{long2015fully}. Building on FCNs, multi-scale feature extraction and fusion techniques have been widely adopted. Chen et al. enhanced DeepLab by incorporating an encoder-decoder architecture for effective multi-scale context aggregation \cite{chen2018encoder}, while Zhao et al. introduced pyramid pooling to capture context from regions of varying scales \cite{zhao2017pyramid}.
Channel and self-attention mechanisms further improved segmentation by capturing global semantic information. For example, RefineNet \cite{lin2017refinenet} employs multi-path refinement with channel attention for high-resolution segmentation, and CARS \cite{choi2020cars} applies channel-wise attention for enhanced regional focus. 
Context-based models leverage extensive background information to refine segmentation, as demonstrated by OCNet, which aggregates object context to improve semantic understanding \cite{yuan2021ocnet}.
Edge detection also provides valuable cues, enhancing boundary accuracy in segmentation. Li et al. leveraged deep learning for improved edge detection \cite{li2020improving}, while InverseForm \cite{borse2021inverseform} enhances edge precision in complex scenes. The adoption of vision transformers in segmentation has introduced dense prediction transformers like CSWin, which captures long-range dependencies through cross-shaped windows \cite{dong2022cswin}, and HRFormer, which incorporates high-resolution representations \cite{yuan2021hrformer}.
While these advancements set new standards, challenges remain, especially in real-world conditions where RGB images may be insufficient, such as in low-light or high-speed scenarios. Consequently, multimodal semantic segmentation is gaining importance as a solution to these limitations.

\subsection{Multimodality Semantic Segmentation}
Multimodal semantic segmentation combines diverse data sources, leveraging their complementary strengths to overcome the limitations of single-modality methods \cite{zhang2023delivering}. 
Zhou et al. \cite{zhou2022edge} introduced edge-aware features for RGB-thermal segmentation, enhancing boundary delineation in multimodal contexts. 
Deng et al. \cite{deng2021feanet} employed attention mechanisms to enhance feature representation in real-time RGB-thermal segmentation. 
Zhao et al. \cite{zhao2020didfuse} applied deep image decomposition to effectively fuse infrared and visible images, preserving essential details from both modalities.
In RGB-depth fusion, models like ACNet \cite{hu2019acnet} incorporate attention mechanisms to optimize the integration of RGB and depth data, improving segmentation in complex visibility conditions. 
FuseNet \cite{hazirbas2017fusenet} employs a dual-stream CNN to enhance segmentation by using depth as an auxiliary feature. 
Recent advances have shifted from CNN-based architectures \cite{chen2017deeplab} to Transformer-based models \cite{xie2021segformer}, allowing for a more nuanced balance between global and local feature representations.
Modality fusion approaches vary widely, with many relying on attention mechanisms to selectively merge features. 
For example, CACFNet \cite{zhou2023cacfnet} utilizes cross-attention to integrate contextual information across modalities, strengthening semantic correlations and enhancing feature extraction. 
Alternatively, convolutional modules are also widely used. Reza et al. \cite{reza2023multimodal} introduced specialized convolution layers to fuse multimodal features effectively, while EGFNet \cite{dong2023egfnet} applies gated convolution to prioritize relevant multimodal features, improving fusion quality.
Despite these advancements, many multimodal fusion methods remain RGB-centric, prioritizing RGB features at the cost of neglecting other modalities. To address this, we propose the Unbiased Multiscale Modal Fusion Model for Multimodal Semantic Segmentation, designed to integrate multiple modalities without introducing bias, thus enhancing segmentation performance across diverse real-world scenarios.

\section{Method}
\label{method}
\begin{figure*}
\centering
\includegraphics[width=\linewidth]{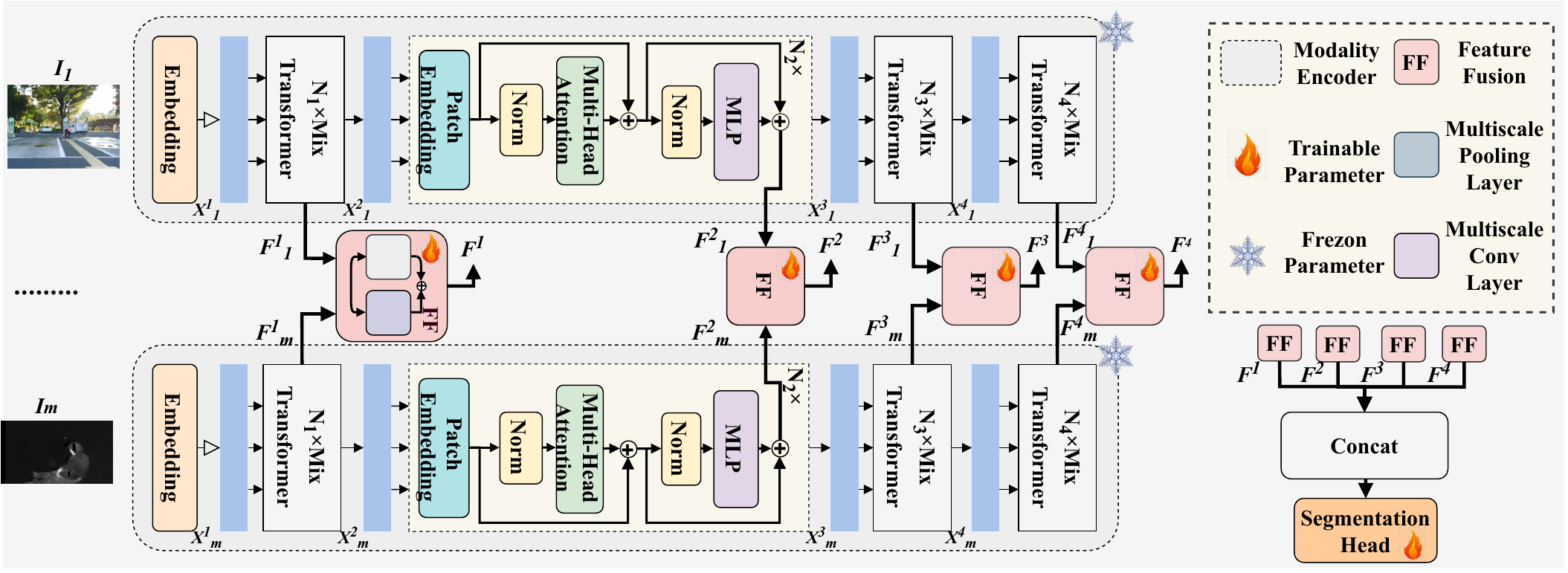}
\caption{Unbiased Multiscale Modal Fusion Model. Utilizing Segformer \cite{xie2021segformer} with frozen parameters as the feature extractor. Each modality's information is fed into respective feature extractors, divided into four distinct scales for unbiased fusion of multiscale information. Each feature fusion layer comprises two modules based on multiscale pooling and convolution, adaptively extracting features with varied scales. In the end, the multiscale information is concatenated and fed into a shared semantic segmentation head to generate segmentation results.}
\label{fig:overall}
\vspace{-10pt}
\end{figure*}

In this section, we first present the problem definition, followed by a detailed presentation of the proposed U3M. 
\subsection{Problem Definition}
Multimodal semantic segmentation seeks to assign a semantic label to each pixel in an image from predefined categories, such as 'car', 'tree', or 'road'. Distinct from traditional semantic segmentation which depends on a single modality, typically RGB images, multimodal semantic segmentation leverages data from various sources or sensors to improve the accuracy and robustness of segmentation.

Given a set \( \mathcal{I} = \{I_1, I_2, \dots, I_M\} \) of images, where \( I_m \in \mathbb{R}^{H \times W \times C_m} \) represents the \( m \)-th modality out of \( M \) total modalities. Here, \( H \), \( W \), and \( C_m \) denote the height, width, and channel size of the image, respectively. The objective of multimodal semantic segmentation is to compute a segmentation map \( S \in \mathcal{P}^{H \times W} \). Here, \( \mathcal{P} = \{1, 2, \dots, N\} \) denotes the set of \( N \) semantic labels. 

Each encoder (\(\text{Enc}_m: \mathbb{R}^{H \times W \times C_m} \rightarrow \mathbb{R}^{H' \times W' \times C_f} \)) processes the corresponding modality \( I_m \), yielding feature maps \( F^m \). These are fused by \( \text{Fusion}: (\mathbb{R}^{H' \times W' \times C_f})^M \rightarrow \mathbb{R}^{H' \times W' \times F'} \) to produce a combined representation \( F \) ($C_f$=$F'$ in this paper). Finally, \( S \) is obtained through a decoder \( \text{Dec}: \mathbb{R}^{H' \times W' \times F'} \rightarrow \mathcal{P}^{H \times W} \).

The effectiveness of a multimodal semantic segmentation model is typically evaluated based on its ability to accurately segment objects and scenes under varying conditions, making use of the additional information provided by the various modalities to overcome the limitations of single-modality segmentation.

\subsection{Overall model Architecture}
\begin{figure*}
\centering
\includegraphics[width=\linewidth]{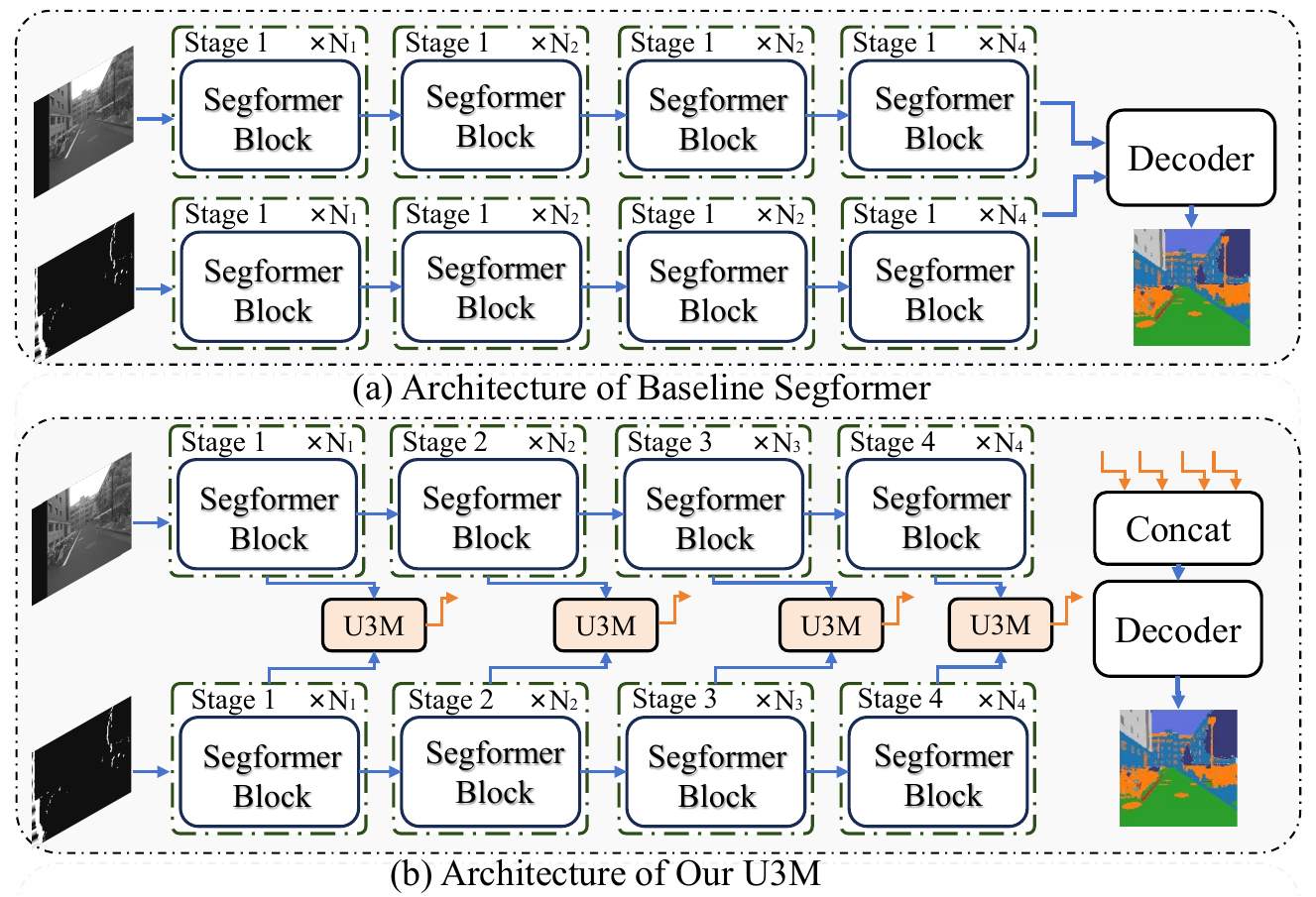}
\caption{Comparison of Our U3M(b) With Baseline Model Segformer\cite{xie2021segformer}(a).}
\label{fig:fig_comparasion_baseline}
\vspace{-10pt}
\end{figure*}

The schema of our model's architecture is presented in Fig. \ref{fig:overall} accommodating \( M \) discrete modalities. The Fig. \ref{fig:fig_comparasion_baseline} show our U3M and Baseline Segformer. The details of Segformer is shown in Fig. \ref{fig:fig_comparasion_baseline}(a) and please refer to \cite{xie2021segformer} for more information. The architecture's sophistication lies in its utilization of modality-specific encoders, which are tailored to distill unique feature hierarchies from each modality, encapsulated by the equation:
\begin{equation}
F_m = \text{Enc}_m (I_m),
\end{equation}
Let \( I_m \in \mathbb{R}^{H \times W \times C_m} \) denote the modality input image for \( m \in \{1,2,\ldots,M\} \), with \( \text{Enc}_m(\cdot) \) as its encoder. Each encoder extracts a set of feature maps at progressively lower resolutions—specifically, at \(\frac{1}{4}, \frac{1}{8}, \frac{1}{16},\) and \(\frac{1}{32}\) of the original resolution, collectively denoted as \( F_m = \{F_{m}^1, F_{m}^2, F_{m}^3, F_{m}^4\} \). For simplicity, we represent the feature map dimensions at the \( i \)-th encoding stage as \( (H'_i \times W'_i \times C_{fi}) \), with \( i \in \{1, 2, 3, 4\} \).
A quartet of fusion blocks, each allied to a corresponding encoder stage, is orchestrated to merge the features from each encoding cascade. The prominent features \( F^i_m \) from every modality are assimilated within the \( i \)-th fusion module:
\begin{equation}
F^i = \text{FusionBlock}^i(\{F^i_m\}_m).
\end{equation}
This process yields a synthesized feature composite \( F = \{ F^1, F^2, F^3, F^4 \} \), with \( F^i \) signifying the fused feature at the \( i \)th stage. Culminating the process, these aggregated features \( F \) are input into an MLP decoder, as elucidated in \cite{xie2021segformer}, to extrapolate the segmentation contours.

\subsection{Modality Feature Encoder}
Utilizing a mix transformer encoder as referenced in \cite{xie2021segformer}, our system effectively extracts hierarchical features from various input data types. Every image \( I_m \) undergoes a patch embedding process, getting segmented into \( 4 \times 4 \) patches as per the method described in \cite{xie2021segformer}, before being processed by the mixed transformer encoder units. Illustrated in Fig. \ref{fig:overall}  is the mix transformer unit's structure, with \( X^i_{m} \) denoted the \( m \)-th modal input for the \( i \)-th mix transformer, which has the shape of \( \mathbb{R}^{H_i \times W_i \times C_i} \). This input is then reshape into a \( N_i \times C_i \) matrix, where \( N_i \) equates to \( H_i \times W_i \), for utilization as the query \( Q \), the key \( K \), and the value \( V \).
In an effort to curtail computational demands, we employ spatial reduction as suggested by \cite{xie2021segformer}, leveraging a reduction ratio \( R \). The matrices \( K \) and \( V \) undergo an initial transformation into \( \frac{N_i}{R} \times C_i \) matrices, followed by a remapping into \( \frac{N_i}{R} \times C_i \) matrices via a linear transformation process. Subsequently, a conventional Multi-Head Self-attention Mechanism (MHSA) is employed to map \( Q, K, V \) into intermediate representations as delineated by:
\begin{equation}
MHSA(Q, K, V) = \text{Concatenate}(head_1, \ldots, head_h)W^O,
\end{equation}
\begin{equation}
head_j = \text{Attention}(QW_j^Q, KW_j^K, VW_j^V).
\end{equation}
In this context, \( h \) signifies the total number of attention heads, with \( W_j^Q \), \( W_j^K \), \( W_j^V \), and \( W^O \) serving as the respective projection matrices within the spaces \( \mathbb{R}^{C_i \times d_k} \) and \( \mathbb{R}^{hd_v \times C_i} \), and \( d_k \), \( d_v \) denoting the dimensions of \( K \), and \( V \). The Attention function is characterized as:
\begin{equation}
\text{Attention}(Q, K, V) = \text{Softmax}\left( \frac{QK^T}{\sqrt{d_k}} \right)V.
\end{equation}
Here, \( Q, K \), and \( V \) correspond to the input query, key, and value matrices, respectively. This MHSA phase is succeeded by a mixing layer composed of two MLPs and a \( 3 \times 3 \) convolutional layer, which provides the necessary positional encoding within the transformer encoder to maximize segmentation efficacy as noted in \cite{xie2021segformer}. The computation within this layer is expressed as:
\begin{equation}
{X}_{\text{in}} = MHSA(Q, K, V),
\end{equation}
\begin{equation}
X_{\text{out}} = \text{MLP}(\text{GELU}(\text{Conv}_{3 \times 3}(\text{MLP}({X}_{\text{in}})))) + {X}_{\text{in}}.
\end{equation}
To conclude, an overlapping patch merge technique is applied to \( X_{\text{out}} \) follow \cite{xie2021segformer}, culminating in the synthesis of the ultimate output.
\subsection{Pyramidal Multiscale Modal Fusion Layer}
\begin{figure}
\centering
\includegraphics[width=0.8\linewidth]{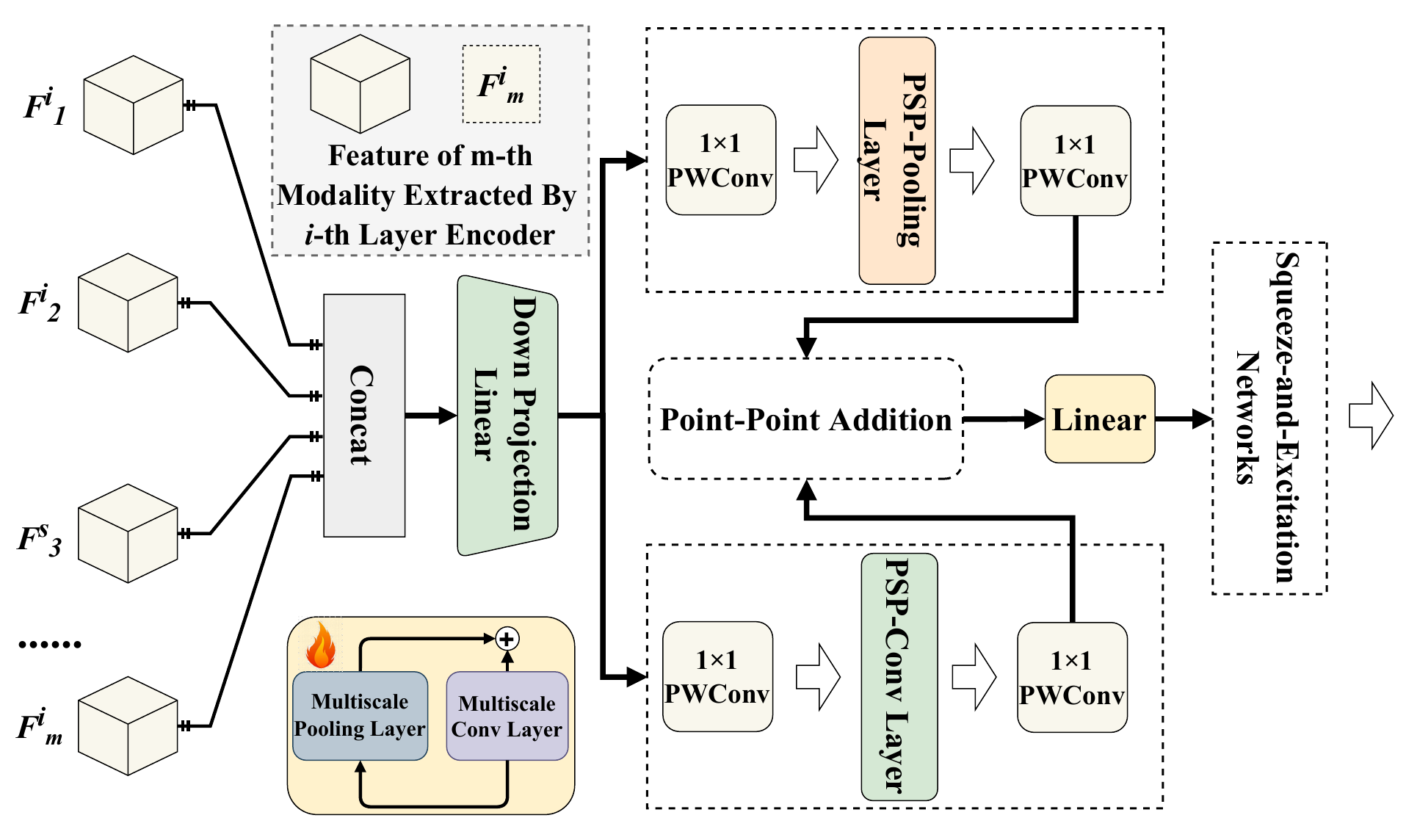}
\caption{Multiscale Feature Fusion Module. To enhance the extraction of information across multiple scales, a multiscale feature extractor is proposed.}
\label{fig:SM}
\vspace{-10pt}
\end{figure}

Feature fusion post-hierarchical extraction is performed via a designated fusion block depicted in Fig. \ref{fig:SM}. This block integrates features from modality-specific encoders across all four stages. Considering \( F^i_m \) as the input features for the \( i \)th block, where \( F^i_m \in \mathbb{R}^{H_i \times W_i \times C_i} \), sourced from \(m\)th modality, we first merge these along the channel axis, obtaining \( F'^i \). Subsequent reduction and combination of channels is achieved through a linear layer, outputting \( \tilde{F}^i \) with a reduced channel count of \( C_i \). This process is mathematically formulated as:
\begin{equation}
\tilde{F}^i = \text{Linear}(\big\Vert_{m=1}^{M} F^{i}_m).
\end{equation}
In this equation, \( \big\Vert \) signifies the concatenation of the modal features within the channel space, scaling down an \( M C_i \)-dimensional input to a \( C_i \)-dimensional output.
To enhance the extraction of information across multiple scales, a multiscale feature extractor is proposed. Specifically, we have designed two modules: the \textit{Pyramidal Convolution-Based Multimodal Information Fusion Layer} and the \textit{Pyramidal Pooling-Based Multimodal Information Fusion Layer}. They respectively utilize convolution and pooling operations across various dimensions to discern information of different granularities within the multimodal fusion features. 

\subsubsection{Pyramidal Pooling-Based Multimodal Information Fusion Layer} The \(i\)th linear fusion feature \( \tilde{F}^i \) is refined using a multiscale feature fusion module. This unit is structured with a pair of convolutional projection layers, enclosing average pooling operations, to facilitate dimensional interlacing. Employing convolutions of sizes \(1 \times 1\), \(2 \times 2\), \(3 \times 3\), and \(6 \times 6\), the module adeptly captures and consolidates features across scales, enhancing them with residual data. Sandwiching the average pooling, the dual projection layers are instrumental in the comprehensive integration of the feature landscape.
\begin{equation}
F_{pooling}^i = \text{Conv}_{1 \times 1}(\tilde{F}^i),
\end{equation}
\begin{equation}
F_{pooling}^{i,k} = \text{Conv}_{1 \times 1}(\text{AvgPooling}_{k \times k}(F_{pooling}^i)),
\end{equation}
\begin{equation}
F_{pooling}^i = \sum_{k\in\{1,2,5,6\}}\text{Upsample}(F_{pooling}^{i,k}),
\end{equation}
\begin{equation}
F_{pooling}^i = \text{Conv}_{1 \times 1}(F_{pooling}^i ).
\end{equation}

\subsubsection{Pyramidal Convolution-Based Multimodal Information Fusion Layer} Similar to the pooling fusion layer, the enhancement of the \(i\)th linear fusion feature \( \tilde{F}^i \) is conducted through a dedicated multiscale feature fusion apparatus. This configuration entails a sequence of convolutional projection layers that enwrap average pooling operations, thereby facilitating sophisticated feature interweaving. With convolutional kernels of dimensions \(3 \times 3\), \(5 \times 5\), and \(7 \times 7\), analogous to those employed by \cite{reza2023multimodal},
\begin{figure}
\centering
\includegraphics[width=0.8\linewidth]{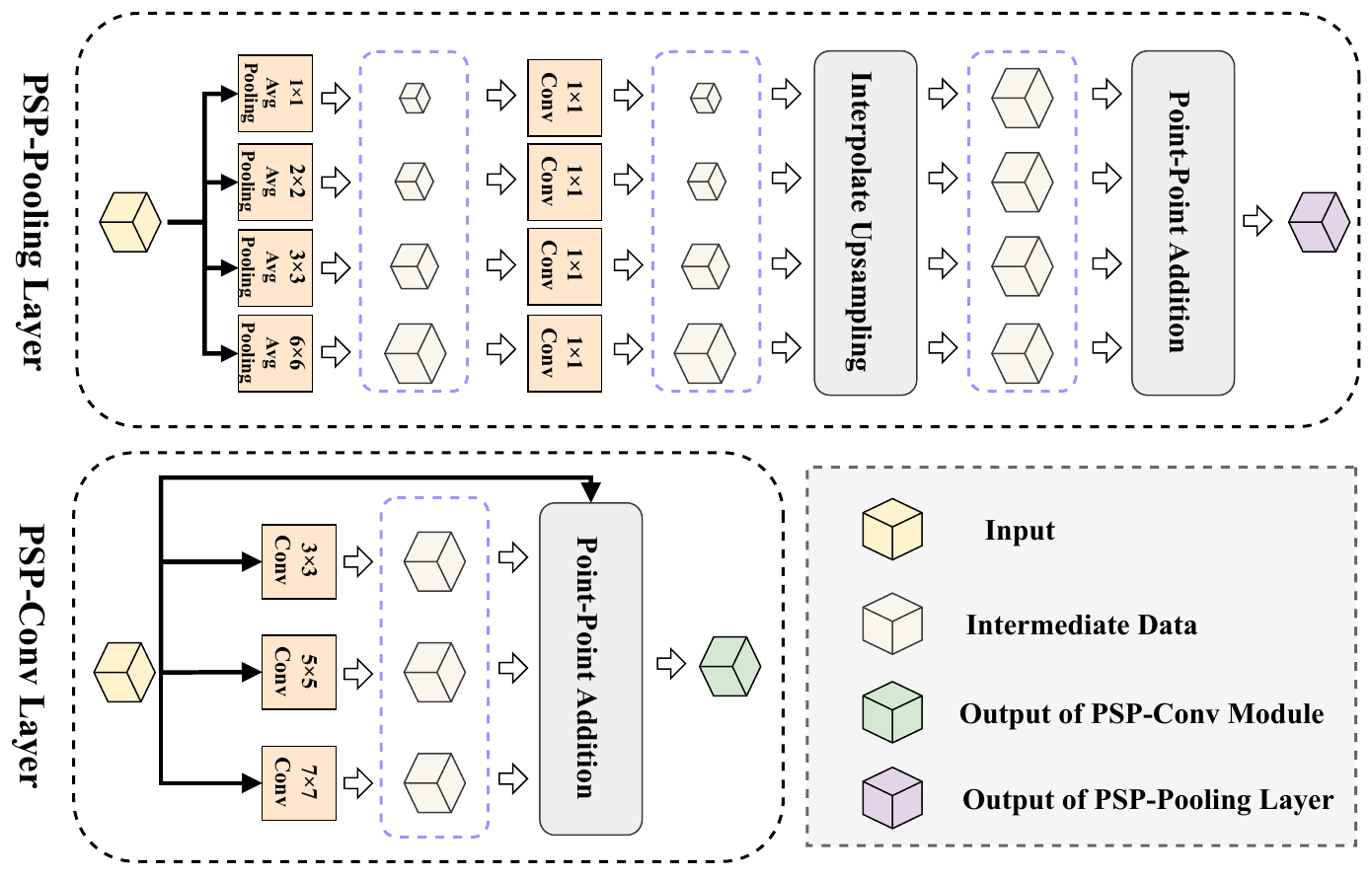}
\caption{Multiscale pooling and convolution. The module capture both local and global features across multiple levels, complementing the backbone's global attention mechanisms.}
\label{fig:PSPNET}
\vspace{-10pt}
\end{figure}

\begin{equation}
F_{conv}^i = \text{Conv}_{1 \times 1}(\tilde{F}^i),
\end{equation}
\begin{equation}
F_{conv}^{i,k}=\text{Conv}_{k \times k}(F_{conv}^i),
\end{equation}
\begin{equation}
F_{conv}^i = \sum_{k \in \{3,5,7\}} (F^i + F_{conv}^{i,k}),
\end{equation}
\begin{equation}
F_{conv}^i = \text{Conv}_{1 \times 1}(F_{conv}^i).
\end{equation}
The two varieties of fine-grained features extracted are fused via addition, 
\begin{equation}
F_{fusion}^i = F_{Pooling}^i + F_{conv}^i.
\end{equation}
Subsequently, $F_{fusion}^i$ passes through a linear layer and a Channel Attention Mechanism (CA) \cite{hu2018squeeze} for feature refinement. 

\subsection{The Complementary of Pyramidal Pooling-Based and Convolution-Based Module.}
The Pyramidal Pooling-Based and Pyramidal Convolution-Based Multimodal Fusion Layers provide complementary multiscale feature extraction. The Pooling-Based layer emphasizes broad, global context by pooling features over larger regions, capturing structural and spatial dependencies. In contrast, the Convolution-Based layer focuses on detailed, local information through varied convolutional kernel sizes, enhancing fine-grained feature extraction. Together, these layers ensure that both global context and local details are integrated effectively, enhancing the model’s ability to handle diverse features across modalities. We show our ablation results in Table \ref{tab:conv_pooling_results}.

\subsection{The Modality Perference of U3M.}
\begin{figure*}
\centering
\includegraphics[width=\linewidth]{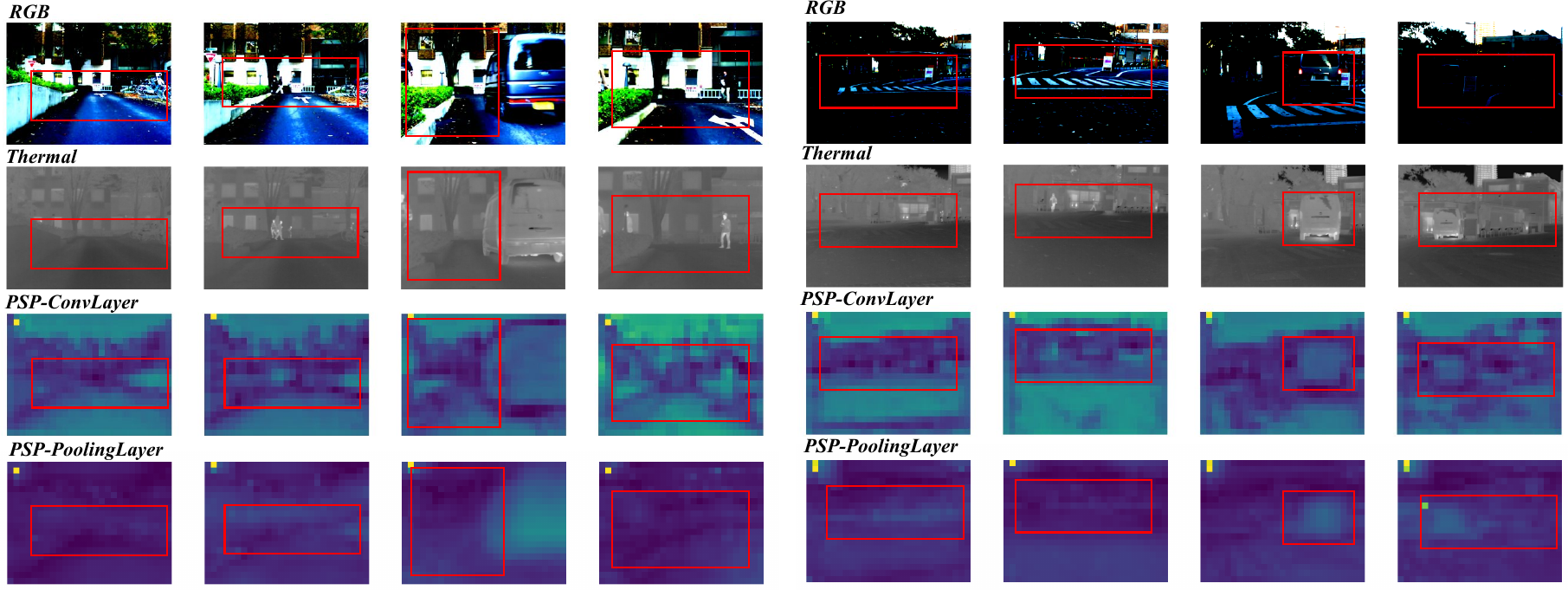}
\caption{U3M Modality Preference Extraction and Multi-scale Information Visualization}
\label{fig:fig_conv_pooling_all}
\vspace{-10pt}
\end{figure*}

Regarding the extraction of modality preferences, adaptive weighting is applied when modalities are mapped to the same subspace. These weightings are adaptively adjusted through model optimization to refine modality preferences. Subsequently, using the information from the shared space, multi-scale feature extraction is performed. Both the PSP-ConvLayer and PSP-PoolingLayer can extract crucial boundary information, which is essential for semantic segmentation. Moreover, the semantic information extracted by each layer complements one another, enabling adaptive fusion. We visulize the feature map of the Pooling-Based and Convolution-Based
Module in Fig. \ref{fig:fig_conv_pooling_all}.

\subsection{Computational Complexity Analysis}
The model’s computational complexity is mainly determined by the convolution, pooling, and feature fusion operations. The complexity of the convolution operation is \( O(HW C k^2) \), where \( H \times W \) is the input size, \( C \) is the number of channels, and \( k \) is the kernel size. For \( N \) different kernel sizes, the total complexity is \( \sum_{i=1}^{N} O(HW C k_i^2) \). Pooling complexity is \( O(HW C p^2) \), and for \( M \) pooling window sizes, it becomes \( \sum_{j=1}^{M} O(HW C p_j^2) \). The feature fusion complexity is \( O(M C_i H W) \). Thus, the total complexity is:
\(O_{total} = \sum_{i=1}^{N} O(HW C k_i^2) + \sum_{j=1}^{M} O(HW C p_j^2) + O(M C_i H W)\).

\subsection{Shared Segmentation Head}
The fused features generated from all the 4 fusion blocks are sent to the shared MLP decoder. We use the decoder design proposed in \cite{xie2021segformer}. The segmentation head shown in Fig. \ref{fig:overall} can be represented as the following equations:
\begin{equation}
\hat{F}^i = \text{Linear}(F_{out}^i), \quad \forall i \in \{1,2,3,4\}
\end{equation}
\begin{equation}
\hat{F}^i = \text{Upsample}(\hat{F}^i), \quad \forall i \in \{1,2,3,4\}
\end{equation}
\begin{equation}
F = \text{Linear}(\hat{F}^1 \parallel \ldots \parallel \hat{F}^i),
\end{equation}
\begin{equation}
P = \text{Linear}(F).
\end{equation}
The first linear layers take the fused features of different shapes and generate features having the same channel dimension. Then the features are up-sampled to \(\frac{1}{4}\) of the original input shape, concatenated along the channel dimension and passed through another linear layer to generate the final fused feature \( F' \). Finally, \( F \) is passed through the last linear layer to generate the predicted segmentation map \( P \).

\subsection{Training Loss}
We use the cross-entropy loss, defined as:
\begin{equation}
\mathcal{L}_{\text{CE}} = -\frac{1}{N} \sum_{i=1}^{N} \sum_{c=1}^{C} y_{i,c} \log(\hat{y}_{i,c}),
\end{equation}
where \( N \) is the number of samples, \( C \) is the total number of classes, \( y_{i,c} \) is the true label indicator for sample \( i \) and class \( c \), \( \hat{y}_{i,c} \) is the predicted probability that sample \( i \) belongs to class \( c \).

\subsection{Overall Framework of the U3M}
We summarize the overall framework of our model as pseudocode shown in Algorithm \ref{pseudocode}:

\section{Experiments}
\label{experiments}
\subsection{Dataset}
The MCubeS dataset \cite{liang2022multimodal} includes paired RGB, Near-Infrared (NIR), Degree of Linear Polarization (DoLP), and Angle of Linear Polarization (AoLP) images for semantic material segmentation across 20 categories. It contains 302, 96, and 102 pairs for training, validation, and testing, each with a resolution of 1224×1024.
The FMB dataset \cite{liu2023multi} is a multi-modal benchmark with 1,500 aligned infrared-visible pairs, annotated for 15 categories. It includes 1,220 pairs for training and 280 for testing, covering diverse conditions like fog and low light for enhanced generalization in autonomous driving applications.
The MFNet dataset \cite{ha2017mfnet} contains 1,569 RGB-Thermal pairs (640×480) across 8 classes, split between 820 daytime and 749 nighttime images. Training includes balanced day and night images, while validation and testing each contain 25\% of both conditions.
The PST900 dataset \cite{shivakumar2020pst900} includes 894 RGB-Thermal pairs with pixel-level annotations for five classes, divided into training and test sets.

\subsection{Experimental Setup and Parameters}
\subsubsection{Experiment Configuration.} We use Segformer as our baseline, and the model variant sizes are indicated in every table that present the experimental results. All experiments were conducted on a computational platform equipped with 4 NVIDIA GeForce RTX 4090 GPUs. To ensure the reproducibility of results, the experiments were performed under consistent hardware and software configurations.

\subsubsection{Parameters.} Our utilized model training parameters is shown in Table \ref{tab:dataset_details}. Data augmentation techniques, including random rotations, scaling, and horizontal flipping, were applied to enhance the model's generalization capabilities.
\begin{table}[h!]
\centering
\small
\caption{Implement Details.}
\label{tab:dataset_details}
\begin{tabular}{lcccc}
\hline
Dataset & Backbone & Batch per GPU & Learning Rate & Image Size \\ 
\hline
FMB \cite{liang2022multimodal} & MIT-B3 & 2 & $1.2 \times 10^{-4}$ & 600 $\times$ 800 \\ 
MCUBES \cite{liu2023multi} & MIT-B4 & 2 & $0.8 \times 10^{-4}$ & 512 $\times$ 512 \\
MFNet \cite{ha2017mfnet} & MIT-B4 & 3 & $0.8 \times 10^{-4}$ & 640 $\times$ 480 \\
PST900 \cite{shivakumar2020pst900} & MIT-B4 & 1 & $0.6 \times 10^{-4}$ & 1280 $\times$ 720 \\ 
\hline
\end{tabular}
\end{table}

Moreover, to demonstrate the training speed the FLOPs for different is shown in Table \ref{tab:dataset_FLOPs}.
\begin{table}[h!]
\centering
\small
\caption{Comparasion of FLOPs for Different Datasets.}
\label{tab:dataset_FLOPs}
\begin{tabular}{lcccc}
\hline
Dataset & Modal & Backbone & FLOPs \\ 
\hline
FMB \cite{liang2022multimodal} & MIT-B3 & RGBT & 94.73G\\ 
MCUBES \cite{liu2023multi} & MIT-B4 & RGBADN & 0.128T\\
MFNet \cite{ha2017mfnet} & MIT-B4 & RGBT &  0.128T\\
PST900 \cite{shivakumar2020pst900} & MIT-B4 & RGBT & 0.128T\\ 
\hline
\end{tabular}
\end{table}

\subsubsection{Evaluation Metric}
We use mean Intersection over Union (mIoU) as metric to evaluate the accuracy of the segmentation model. 
The formula for calculating IoU for a given class \( i \) is as follows:
\begin{equation}
\text{IoU}_i = \frac{TP_i}{TP_i + FP_i + FN_i}
\end{equation}
where \(TP_i\) denotes the true positives for class \( i \), \(FP_i\) denotes the false positives, and \( FN_i \) denotes the false negatives.
The mIoU is then calculated by averaging the IoU values across all classes:
\begin{equation}
\text{mIoU} = \frac{1}{C} \sum_{i=1}^{C} \text{IoU}_i
\end{equation}
where \( C \) represents the total number of classes.

\subsection{Experimental Results}
\begin{table}[ht]
    \centering
    \small
    \caption{Performance comparison on Multimodal Material Segmentation (MCubeS) dataset \cite{liang2022multimodal}. Here A, D, and N represent angle of linear polarization (AoLP), degree of linear polarization (DoLP), and near-infrared (NIR) respectively.}
    \resizebox{\textwidth}{!}{
        \begin{tabular}{lcccccccccc}
            \hline
            Modalities & DRConv & DDF & TransFuser & DeepLabv3+ & MMTM \\ 
            \hline
            RGB-A-D-N  & 34.63 & 36.16 & 37.66 & 38.13 & 39.71  \\
            \hline
            FuseNet & MCubeSNet & CMNeXt & Baseline & U3M (MIT-B4) \\
            \hline
            40.58 & 42.46 & \textcolor{blue}{51.54} & \textcolor{green}{50.11} & \textcolor{red}{51.69} \\
            \hline
        \end{tabular}
    }
    \label{tab:mcubes_performance}
\end{table}
\subsubsection{Results on Mcubes Dataset.}
Table \ref{tab:mcubes_performance} compares various segmentation methods on the MCubeS dataset \cite{liang2022multimodal} using multiple modalities (RGB, AoLP, DoLP, and NIR). The reported results is from \cite{zhang2023delivering}. Our model, U3M (MIT-B4), achieves the highest mean Intersection over Union (mIoU) at 51.69\%, slightly outperforming CMNeXt \cite{zhang2023delivering} at 51.54\%. Unlike previous models, U3M leverages a multi-scale feature extraction strategy, allowing it to capture detailed information across scales and reduce modality bias. Compared to other models, such as MCubeSNet \cite{liang2022multimodal} (42.46\%) and FuseNet \cite{hazirbas2017fusenet} (40.58\%), U3M demonstrates superior segmentation accuracy, showcasing its robustness and potential for real-world applications requiring precise and unbiased material identification.

\begin{algorithm}
\small
\caption{Pseudocode of U3M}
\label{pseudocode}
\begin{algorithmic}[1]
\REQUIRE $I_m$: Input image for each modality
\ENSURE $P$: The final segmentation result

\STATE \textbf{Step 1: Modality-Specific Encoding}
\FOR{$m = 1$ to $M$}
\STATE $F_m = \text{Enc}_m(I_m)$ \# Encode each modality
\ENDFOR
\STATE $F_m = \{F_m^1, F_m^2, F_m^3, F_m^4\}$ \# Multiscale feature maps

\STATE \textbf{Step 2: Feature Fusion}
\FOR{$i = 1$ to $4$}
    \STATE $F^i_{downsample} = \text{Downsample}^i(\{F_m^i\}_{m=1}^M)$ \# To shared space
    \STATE $F^i_{pooling} = \text{PoolingLayer}^i(F^i_{downsample})$
    \STATE $F^i_{conv} = \text{ConvLayer}^i(F^i_{downsample})$
    \STATE $F_i = F^i_{pooling}+F^i_{conv}$ \# Fuse features at stage $i$
    \STATE \textbf{Release} $F^i_{downsample}, F^i_{pooling}, F^i_{conv}$ \# Release temporary variables
\ENDFOR
\STATE $F = \{F_1, F_2, F_3, F_4\}$ \# Fused features across stages

\STATE \textbf{Step 3: Decoding for Segmentation}
\STATE $P = \text{MLP\_Decoder}(F)$  
\RETURN $P$
\end{algorithmic}
\end{algorithm}

\begin{table*}[ht]
\centering
\caption{Per-class \% IoU comparison on MCubeS dataset. Our proposed model shows better performance in detecting most of the classes compared to the current state-of-the-art models.}
\label{tab:per_class_iou}
\resizebox{\textwidth}{!}{%
\begin{tabular}{lcccccccccccccccccccccc}
\hline
Methods     & Asphalt & Concrete & Metal & Road marking & Fabric & Glass & Plaster & Plastic & Rubber & Sand & Gravel\\
\hline
MCubeSNet \cite{liang2022multimodal} & \textcolor{blue}{85.7} & 42.6 & 47.0 & 59.2 & 12.5 & 44.3 & \textcolor{red}{3.0} & 10.6 & 12.7 & 66.8 & \textcolor{blue}{67.1}\\
CMNeXt \cite{zhang2023delivering} & 84.3 & \textcolor{red}{44.9} & \textcolor{blue}{53.9} & \textcolor{red}{74.5} & 32.3 & \textcolor{red}{54.0} & 0.8 & \textcolor{red}{28.3} &  \textcolor{red}{29.7} & \textcolor{blue}{67.7} & 66.5 \\
U3M (MIT-B4) & \textcolor{red}{86.2} & \textcolor{blue}{44.5} & \textcolor{red}{55.1} & \textcolor{blue}{68.0} & \textcolor{red}{33.4} & \textcolor{blue}{53.9} & \textcolor{blue}{1.2} & \textcolor{blue}{26.3} & 26.9 & \textcolor{red}{68.2} & \textcolor{red}{71.7}\\
\hline
Methods  & Ceramic & Cobblestone & Brick & Grass & Wood & Leaf & Water & Human & Sky & Mean \\
\hline
MCubeSNet \cite{liang2022multimodal}&\textcolor{red}{27.8} & 65.8 & 36.8 & 54.8 & 39.4 & 73.0 & 13.3 & 0.0 & 94.8 & 42.9 \\
CMNeXt \cite{zhang2023delivering}& \textcolor{blue}{27.7} & \textcolor{blue}{68.5} & \textcolor{blue}{42.9} & \textcolor{blue}{58.7} & \textcolor{red}{49.7} & \textcolor{blue}{75.4} & \textcolor{blue}{55.7} & \textcolor{red}{18.9} & \textcolor{red}{96.5} & \textcolor{blue}{51.5} \\
U3M (MIT-B4) & 25.0 & \textcolor{red}{73.5} & \textcolor{red}{44.1} & \textcolor{red}{59.7} & \textcolor{blue}{47.4}  & \textcolor{red}{76.4} & \textcolor{red}{63.8} & \textcolor{blue}{12.2} & \textcolor{blue}{96.4}  & \textcolor{red}{51.7} \\
\hline
\end{tabular}%
}
\end{table*}

The mIoU results of each category from the MCubeS dataset provide a nuanced view of the segmentation performance across diverse material categories, as shown in Table \ref{tab:per_class_iou}. Our proposed model demonstrates robust performance, often surpassing state-of-the-art models in per-class IoU metrics. Notably, our model achieves superior results in classes such as 'Leaf' (76.4), 'Water' (63.8), and 'Cobblestone' (73.5), indicating its proficiency in handling complex textures and varied lighting conditions that these materials present. However, some categories like 'Human' (12.2) and 'Plastic' (26.3) exhibit weaker performance, suggesting potential areas for further model refinement. This underperformance could be attributed to the challenges associated with the high variability in human appearances and the often subtle differences in plastic materials' visual characteristics under different conditions. Comparatively, our model's performance in the 'Rubber' (71.7) and 'Leaf' (76.4) categories is particularly noteworthy, underscoring its effectiveness in segmenting materials with distinct textural properties. The overall mean IoU of 51.7 places our model competitively within the landscape of current methods, closely following the CMNeXt model, which exhibits a slightly lower mean IoU of 51.5.
\begin{table}[ht]
    \centering
    \small
    \caption{Performance comparison on FBM dataset. We show performance for different methods from already published works.}
    \resizebox{\textwidth}{!}{
        \begin{tabular}{lccccccccccc}
            \hline
            Modalities & GMNet & LASNet & EGFNet & FEANet & DIDFuse \\
            \hline
            RGB - Infrared & 49.2 & 42.5 & 47.3 & 46.8 & 50.6 & \\
            \hline
            ReCoNet & U2Fusion & TarDAL & SegMiF & Baseline (MIT - B3) & U3M (MIT - B3) \\
            \hline
            50.9 & 47.9 & 48.1 & \textcolor{blue}{54.8} & \textcolor{green}{54.5} & \textcolor{red}{60.8} \\
            \hline
        \end{tabular}
    }
    \label{tab:fbm_performance}
\end{table}
\begin{table*}[ht]
\centering
\caption{Per-class \% IoU comparison on FMB \cite{liu2023multi} dataset for both RGB only and RGB-infrared modalities. T-Lamp and T-Sign stand for Traffic Lamp and Traffic Sign respectively.}
\label{tab:per_class_iou_fmb}
\scalebox{0.65}{
\begin{tabular}{lcccccccccc}
\hline
Methods & Modalities & Car & Person & Truck & T-Lamp & T-Sign & Building & Vegetation & Pole & \% mIoU \\
\hline
GMNet    & RGB-Infrared & 79.3 & 60.1 & 22.2 & 21.6 & 69.0 & 79.1 & 83.8 & 39.8 & 49.2 \\
LASNet   & RGB-Infrared & 72.6 & 48.6 & 14.8 & 2.9  & 59.0 & 75.4 & 81.6 & 36.7 & 42.5 \\
EGFNet   & RGB-Infrared & 77.4 & 63.0 & 17.1 & 25.2 & 66.6 & 77.2 & 83.5 & 41.5 & 47.3 \\
FEANet   & RGB-Infrared & 73.9 & 60.7 & 32.3 & 13.5 & 55.6 & 79.4 & 81.2 & 36.8 & 46.8 \\
DIDFuse  & RGB-Infrared & 77.7 & 64.4 & 28.8 & 29.2 & 64.4 & 78.4 & 82.4 & 41.8 & 50.6 \\
ReCoNet  & RGB-Infrared & 75.9 & \textcolor{blue}{65.8} & 14.9 & 34.7 & 66.6 & 79.2 & 81.3 & 44.9 & 50.9 \\
U2Fusion & RGB-Infrared & 76.6 & 61.9 & 14.4 & 28.3 & 68.9 & 78.8 & 82.2 & 42.2 & 47.9 \\
TarDAL   & RGB-Infrared & 74.2 & 56.0 & 18.8 & 29.6 & 66.5 & 79.1 & 81.7 & 41.9 & 48.1 \\
SegMiF   & RGB-Infrared & 78.3 & 65.4 & \textcolor{red}{47.3} & \textcolor{blue}{43.1} & 74.8 & \textcolor{red}{82.0} & 85.0 & \textcolor{red}{49.8} & 54.8 \\
\hline
U3M (MIT-B3) & RGB          & \textcolor{red}{83.3} & 57.6 & 41.6 & 42.7 & \textcolor{blue}{78.3} & \textcolor{blue}{81.7} & \textcolor{blue}{85.6} & \textcolor{blue}{49.5} & \textcolor{blue}{60.5} \\
U3M (MIT-B3) & RGB-Infrared & \textcolor{blue}{82.3} & \textcolor{red}{66.0} & \textcolor{blue}{41.9} & \textcolor{red}{46.2} & \textcolor{red}{81.0} & 81.3 & \textcolor{red}{86.8} & 48.8 & \textcolor{red}{60.8} \\
\hline
\end{tabular}}
\end{table*}

\subsubsection{Results on FMB Dataset.}
Table \ref{tab:fbm_performance} compares mIoU scores on the FMB dataset \cite{liu2023multi} using RGB-Infrared modalities, highlighting each model's capacity for semantic differentiation under diverse lighting conditions. The reported baseline results are taken from \cite{liu2023multi}. Our U3M model (MIT-B3) achieves the highest mIoU at 60.8\%, surpassing SegMiF (54.8\%) and ReCoNet (50.9\%). U3M's multi-scale feature extraction and balanced RGB-infrared fusion capture complementary cues without modality bias, effectively combining RGB appearance details with infrared thermal information for robust segmentation across varied conditions.

Table \ref{tab:per_class_iou_fmb} presents the per-class IoU comparison on the FMB dataset for RGB-only and RGB-Infrared modalities. U3M (RGB-Infrared) achieves the highest IoU on most categories, including `Person' (66.0), `T-Lamp' (46.2), `T-Sign' (81.0), and `Vegetation' (86.8), while remaining highly competitive on `Car' (82.3) and `Building' (81.3). On the `Truck' category, U3M ranks second (41.9), trailing SegMiF (47.3), likely due to class imbalance and appearance similarity with other large vehicles. Overall, U3M leads all compared methods with 60.8\% mIoU. Furthermore, compared with the RGB-only variant, incorporating the infrared modality consistently boosts recognition under challenging lighting, yielding notable gains on `Person' (57.6 to 66.0), `T-Lamp' (42.7 to 46.2), and `T-Sign' (78.3 to 81.0).

\begin{table}[htbp]
    \centering
    \small
    \caption{Performance comparison on MFNet dataset.}
    \resizebox{\textwidth}{!}{
        \begin{tabular}{lcccccccccc}
            \hline
            Modalities & DFN & MFNet & CCNet & SegHRNet & APCNet \\
            \hline
            RGB - Infrared & 47.5 & 39.7 & 43.3 & 51.3 & 49.0 \\ 
            \hline
            RTFNet & ABMDRefineNet & EGFNet - 152 \cite{zhou2022edge} & Baseline (MIT - B3) & U3M (MIT - B4) \\
            \hline
            \textcolor{green}{53.2} & \textcolor{blue}{54.8} & \textcolor{blue}{54.8} & 51.8 & \textcolor{red}{55.6} \\
            \hline
        \end{tabular}
    }
    \label{tab:mfnet_performance}
\end{table}

\subsubsection{Results on MFNet Dataset.}
Table \ref{tab:mfnet_performance} presents a performance comparison of various methods on the MFNet dataset using RGB-Infrared modalities. The results is from \cite{zhou2022edge}. Our proposed method, U3M (MIT-B4), achieves the highest mIoU of 55.6\%, surpassing previous models and demonstrating significant advancements in segmentation accuracy. Notably, U3M outperforms the previous best-performing method, ABMDRefineNet and EGFNet-152 (both at 54.8\%) and RTFNet (53.2\%), highlighting its capability to leverage RGB-Infrared fusion more effectively.
While other methods, such as DFN with an mIoU of 47.5\%, APCNet with 49.0\%, and SegHRNet with 51.3\%, show improvements in performance, they still fall short compared to U3M. This gap underscores the advantages of our model's innovative approach to modality fusion and feature extraction, which likely enables it to capture complementary information between RGB and infrared more effectively, resulting in enhanced segmentation accuracy. U3M's robust performance highlights its potential applicability in real-world scenarios where precise material differentiation is essential, even under challenging environmental conditions.

\subsubsection{Results on PST900 Dataset.}
Table \ref{tab:PST900_SOTA} compares the performance of various methods on the PST900 dataset for RGB-Thermal semantic segmentation, measured in terms of mean Intersection over Union (mIoU), with higher values indicating better segmentation accuracy. The result is from \cite{zhao2023fdcnet}.
Several established methods are listed, each utilizing both RGB and Thermal modalities. Older approaches, like RTFNet and PSTNet, demonstrate relatively lower mIoU scores of 60.46\% and 68.36\%, respectively, reflecting earlier model architectures with simpler fusion techniques. More recent models, such as MTANet, MFFENet, and GCGLNet, show notable improvements in segmentation accuracy, each exceeding 78\% mIoU, with GCGLNet reaching 83.24\%. The GMNet method stands out among the existing models, achieving 84.12\%, which highlights its capability in leveraging RGB-Thermal fusion for better segmentation.
The proposed U3M model achieves the highest performance with an mIoU of 85.08\%, outperforming GMNet by nearly 1\%. This result suggests that U3M effectively integrates RGB and Thermal features, achieving superior segmentation accuracy over previous models. The inclusion of U3M as the top-performing method underscores its advanced feature fusion and alignment capabilities tailored to the PST900 dataset.
\begin{table}[ht]
    \centering
    \tiny 
    \caption{Performance comparison on PST900 dataset.}
    \resizebox{\textwidth}{!}{
        \begin{tabular}{lcccccccccccc}
            \hline
            Modalities & RTFNet & PSTNet & EGFNet & MTANet & MFFENet & GMNet & CGFNet  \\
            \hline
            RGB - Thermal & 60.46 & 68.36 & 78.51 & 78.60 & 78.98 & \textcolor{blue}{84.12} & 78.03 \\
            \hline
            GCNet & GEBNet & GCGLNet & DHFNet & MDRNet++ & FDCNet & Baseline (MIT-B4) & U3M (MIT-B4) \\
            \hline
            82.58 & 81.15 & \textcolor{green}{83.24} & 82.19 & 74.62 & 77.11 & 35.85 & \textcolor{red}{85.08} \\
            \hline
        \end{tabular}
    }
    \label{tab:PST900_SOTA}
\end{table}

\subsection{Ablation Experiment}
\textbf{1) Ablation experiment on different modalities}. Table \ref{tab:performance_comparison_different_modalities} presents the mIoU scores for semantic segmentation on the Multimodal Material Segmentation (MCubeS) dataset, comparing various models with different modality combinations: RGB, RGB-A, RGB-A-D, and RGB-A-D-N. Our model achieves notable improvements in segmentation accuracy with each added modality. Starting with RGB alone, it attains a mIoU of 49.22, outperforming MCubeSNet's 33.70 and CMNeXt's 48.16. With RGB-A (including AoLP), our model slightly improves to 49.89, surpassing CMNeXt’s 48.42. A more marked gain is seen with RGB-A-D (adding DoLP), yielding 50.26 compared to CMNeXt's 49.48. Finally, the complete RGB-A-D-N combination (adding NIR) leads to our model’s peak performance at a mIoU of 51.69, outperforming CMNeXt's 51.54 and MCubeSNet’s 42.86. This incremental enhancement highlights the benefit of multimodal integration, particularly with NIR, which enhances material feature consistency in varying light conditions.
\begin{table}[ht]
\centering
\caption{Performance evaluation (measured in \% mIoU) on the Multimodal Material Segmentation (MCubeS) dataset \cite{liang2022multimodal} across various modality pairings is presented. The modalities A, D, and N correspond to angle of linear polarization (AoLP), degree of linear polarization (DoLP), and near-infrared (NIR), respectively.}
\label{tab:performance_comparison_different_modalities}
\scalebox{1.0}{
\begin{tabular}{lccc}
\toprule
Modalities & MCubeSNet \cite{liang2022multimodal} & CMNeXt \cite{zhang2023delivering} & (Ours) \\
\midrule
RGB        & 33.70               & 48.16            & \textcolor{red}{49.22}            \\
RGB-A      & 39.10               & 48.42            & \textcolor{red}{49.89}             \\
RGB-A-D    & 42.00               & 49.48            & \textcolor{red}{50.26}             \\
RGB-A-D-N  & 42.86               & 51.54            & \textcolor{red}{51.69}             \\
\bottomrule
\end{tabular}%
}
\end{table}

\textbf{2) Ablation experiment on different module combinations}. Table \ref{tab:modules_combination_performance} compares the impact of various module combinations on the MCubeS dataset's segmentation performance. Starting from a Linear Layer baseline with a mIoU of 49.39, each additional module further improves accuracy. Adding Channel Attention increases the mIoU to 50.34, suggesting improved feature relevance through channel re-weighting. A more substantial gain appears with the Pyramid Scene Parsing (PSP) module, reaching 50.62, as its multi-scale context aggregation enhances segmentation detail. Our U3M model, integrating RGB-ADN modalities, achieves the highest mIoU at 51.69, demonstrating the effectiveness of combining RGB with AoLP, DoLP, and NIR in complex segmentation tasks. This result underscores U3M's robustness in distinguishing diverse material types within the MCubeS dataset.
\begin{table}[ht]
\centering
\caption{Performace comparison on Mcubes dataset with different combinations of proposed modules \cite{liu2023multi}.}
\scalebox{1.0}{
\begin{tabular}{lcc}
\hline
Methods            & Modalities  & \% mIoU \\
\hline
Linear Layer Only   & RGB-ADN & 49.89    \\
Linear Layer + ChannelAttention   & RGB-ADN & 50.34    \\
Linear Layer + PSPModule   & RGB-ADN & 50.62   \\
  U3M   & RGB-ADN & \textcolor{red}{51.69}    \\
\hline
\end{tabular}}
\label{tab:modules_combination_performance}
\end{table}

\textbf{2) Ablation Experiment on multiscale modal fusion module}. The data presented in Table \ref{tab:conv_pooling_results} compares convolution and pooling configurations on the RGB-D Mcubes Dataset, emphasizing the importance of multi-scale information extraction and the synergy between convolution and pooling layers. When pooling sizes are fixed, larger convolutional kernels tend to yield better feature extraction; however, they still fall short of the performance achieved by multi-scale convolutional configurations working together. Similarly, when convolution settings remain constant, larger pooling scales improve performance but do not match the effectiveness of multi-scale pooling.

In configurations where both components operate in synergy—particularly with multi-scale settings for both convolution and pooling—the model demonstrates the highest levels of performance. This is likely because multi-scale convolutions can capture diverse spatial frequencies, while multi-scale pooling allows the network to retain both fine-grained and coarse-grained features across various receptive fields. Therefore, the results strongly indicate that a coordinated convolution-pooling structure is crucial for achieving balanced and comprehensive feature representation.
\begin{table}[h]
\centering
\caption{Comparison of Convolution and Pooling Configurations on RGB-D Mcubes Dataset\cite{liu2023multi}}
\label{tab:conv_pooling_results}
\begin{tabular}{llc}
\hline
\textbf{Configuration} & \textbf{\% mIoU} \\ \hline
conv=[1,1,1], pooling=[1,2,3,6] & 48.51 \\ 
conv=[3,3,3], pooling=[1,2,3,6] & 50.55 \\
conv=[7,7,7], pooling=[1,2,3,6] & 50.95 \\ 
\hline
conv=[3,5,7], pooling=[1,1,1,1] & 5.26 \\ 
conv=[3,5,7], pooling=[3,3,3,3] & 49.74 \\ 
conv=[3,5,7], pooling=[6,6,6,6] & 50.68 \\  
\hline
conv=[3,5,7], pooling=[$\phi$] & 50.49 \\ 
conv=[$\phi$], pooling=[1,2,3,6] & 22.04 \\ 
\hline
conv=[3,5,7], pooling=[1,2,3,6] & \textcolor{red}{51.20} \\ \hline
\end{tabular}
\end{table}

\subsection{Further Analysis}
Despite the strong performance of the U3M model, there are several limitations to address for future improvements.
\textbf{Generalization to Other Scenarios.}
The model performs well on controlled datasets like MCubeS and FBM, achieving high segmentation accuracy through effective feature integration across RGB, thermal, and infrared modalities. While some models exhibit bias towards specific conditions or modalities, our approach leverages a multi-scale fusion mechanism that captures both global and local information, enhancing its adaptability across diverse scenarios. This multi-scale capability allows our model to robustly handle varying lighting, occlusions, and material diversity, making it particularly valuable for applications such as autonomous driving and environmental monitoring, where real-time responsiveness and adaptability to dynamic conditions are essential. Testing on the MFNet and PST900 datasets further demonstrates the model’s versatility and generalization capacity, reinforcing its potential for real-world deployment in complex environments.

\textbf{Performance in Specific Categories.}
While the model achieves high segmentation accuracy in categories like 'Leaf' (76.4), 'Water' (63.8), and 'Cobblestone' (73.5), it performs poorly in categories like 'Human' (12.2) and 'Plastic' (26.3). These challenges arise from high intra-class variability in human appearances and the subtle visual features of plastic materials, which can be influenced by lighting and texture. To improve performance in these categories, further data augmentation or refined model architecture may be necessary.

\textbf{Computational Resources.}
U3M was trained on four NVIDIA 4090 GPUs; however, it requires only about 8GB of memory per GPU with a batch size of 1, indicating efficient memory usage. Additionally, the model’s design supports fast inference on minimal resources, allowing deployment on a single lower-powered GPU, like an NVIDIA 2060. This efficiency underscores U3M’s potential for high-performance applications without demanding extensive hardware.
  
\subsection{Visulization}
\begin{figure*}
\centering
\includegraphics[width=\linewidth]{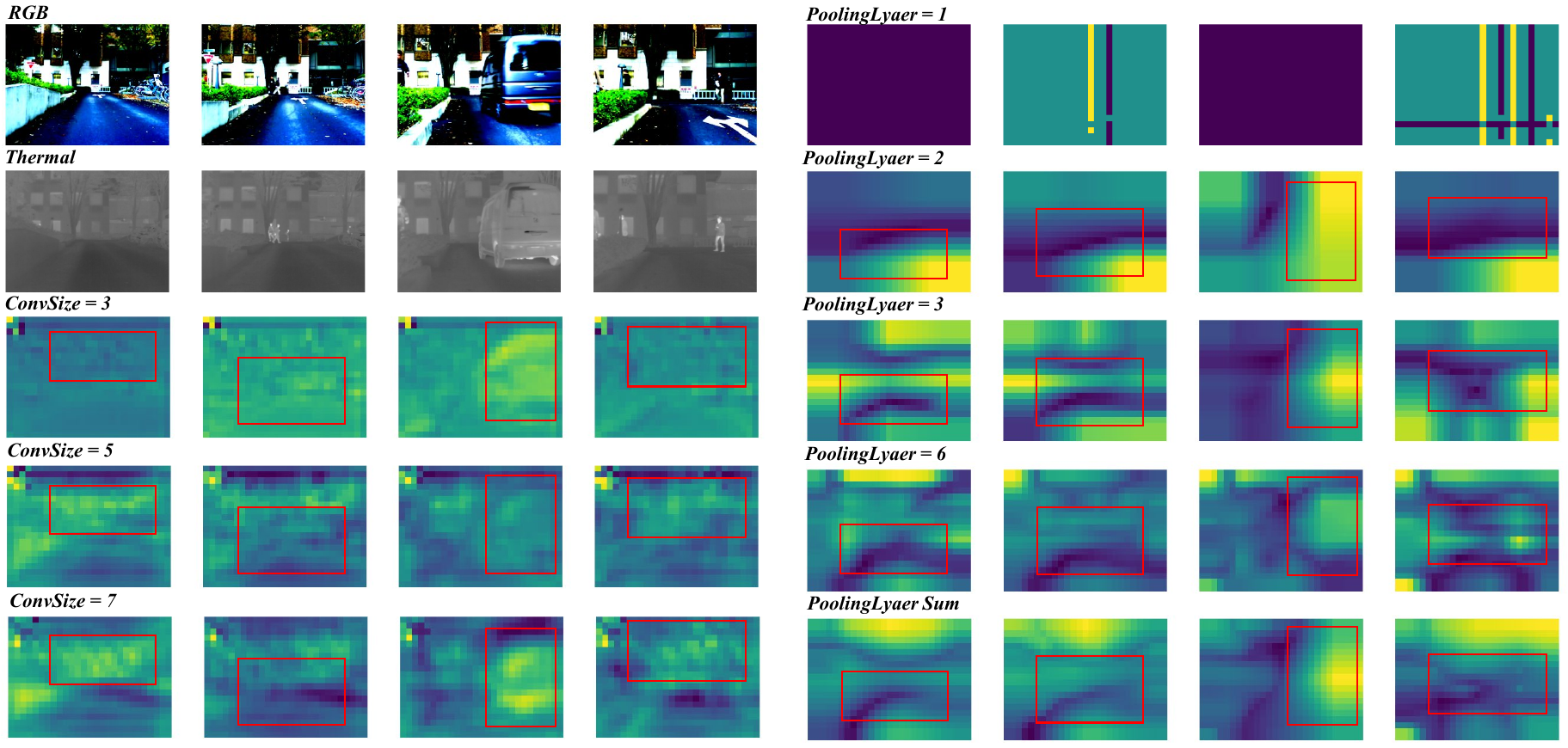}
\caption{Visualization of Feature Extraction at Different Scales of Example 1.}
\label{fig:fig_conv_pooling_diffsize_1}
\vspace{-10pt}
\end{figure*}

\begin{figure*}
\centering
\includegraphics[width=\linewidth]{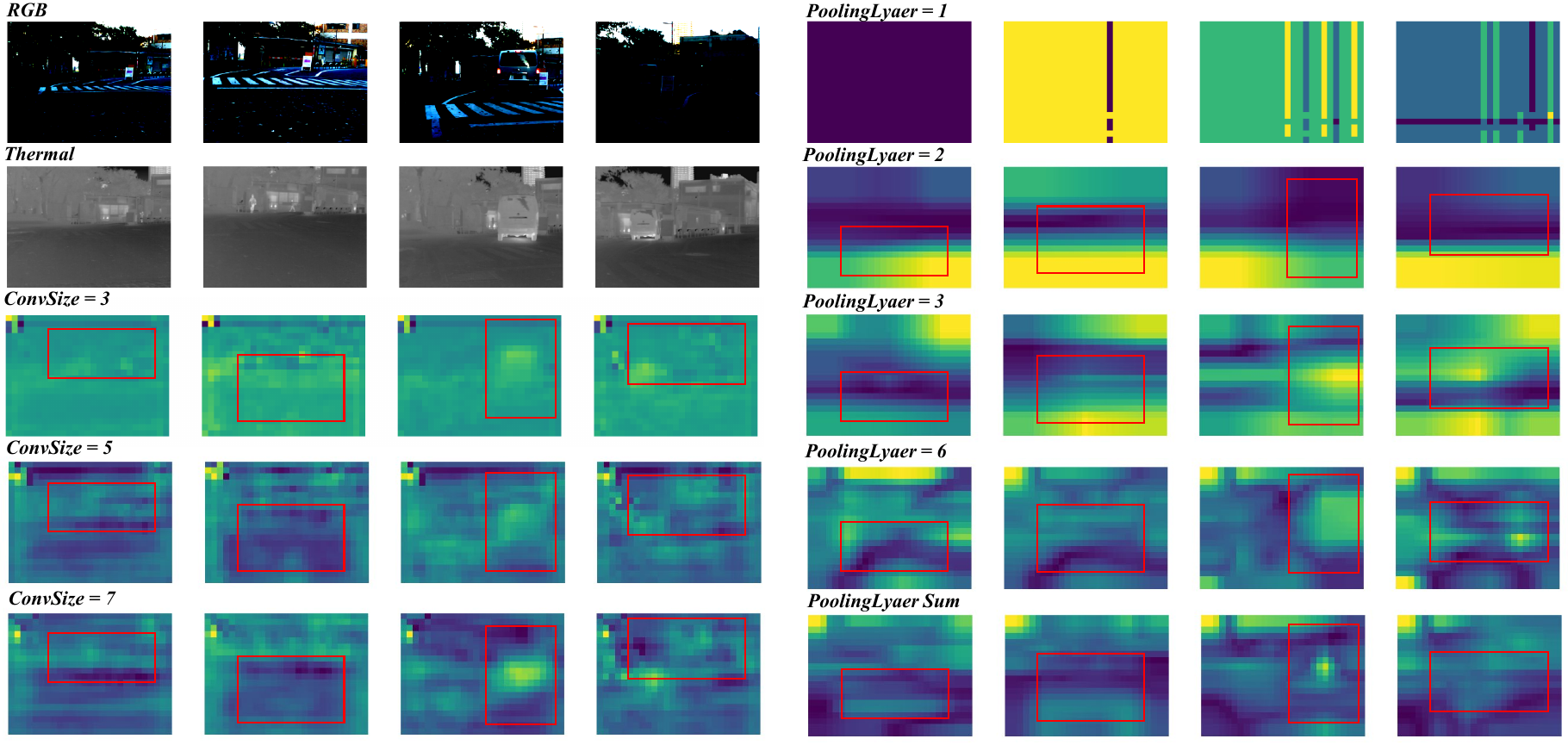}
\caption{Visualization of Feature Extraction at Different Scales of Example 2.}
\label{fig:fig_conv_pooling_diffsize_2}
\vspace{-10pt}
\end{figure*}

\textbf{1) The Complementarity of Feature Extraction} in Convolutional and Pooling Models across Different Scales. Fig. \ref{fig:fig_conv_pooling_diffsize_1} and Fig. \ref{fig:fig_conv_pooling_diffsize_2} demonstrate how combining convolutional layers with kernel sizes of 3, 5, and 7 and pooling sizes of 1, 2, 3, and 6 enhances segmentation. This combination effectively captures a spectrum of feature details and contextual information: smaller kernels and pooling sizes emphasize fine details, improving boundary accuracy and small-object detection, while larger kernels and pooling sizes capture broader spatial patterns, aiding in the segmentation of larger regions. Together, these configurations complement each other, enhancing segmentation performance across diverse object scales and complexities.

\begin{figure*}
\centering
\includegraphics[width=\linewidth]{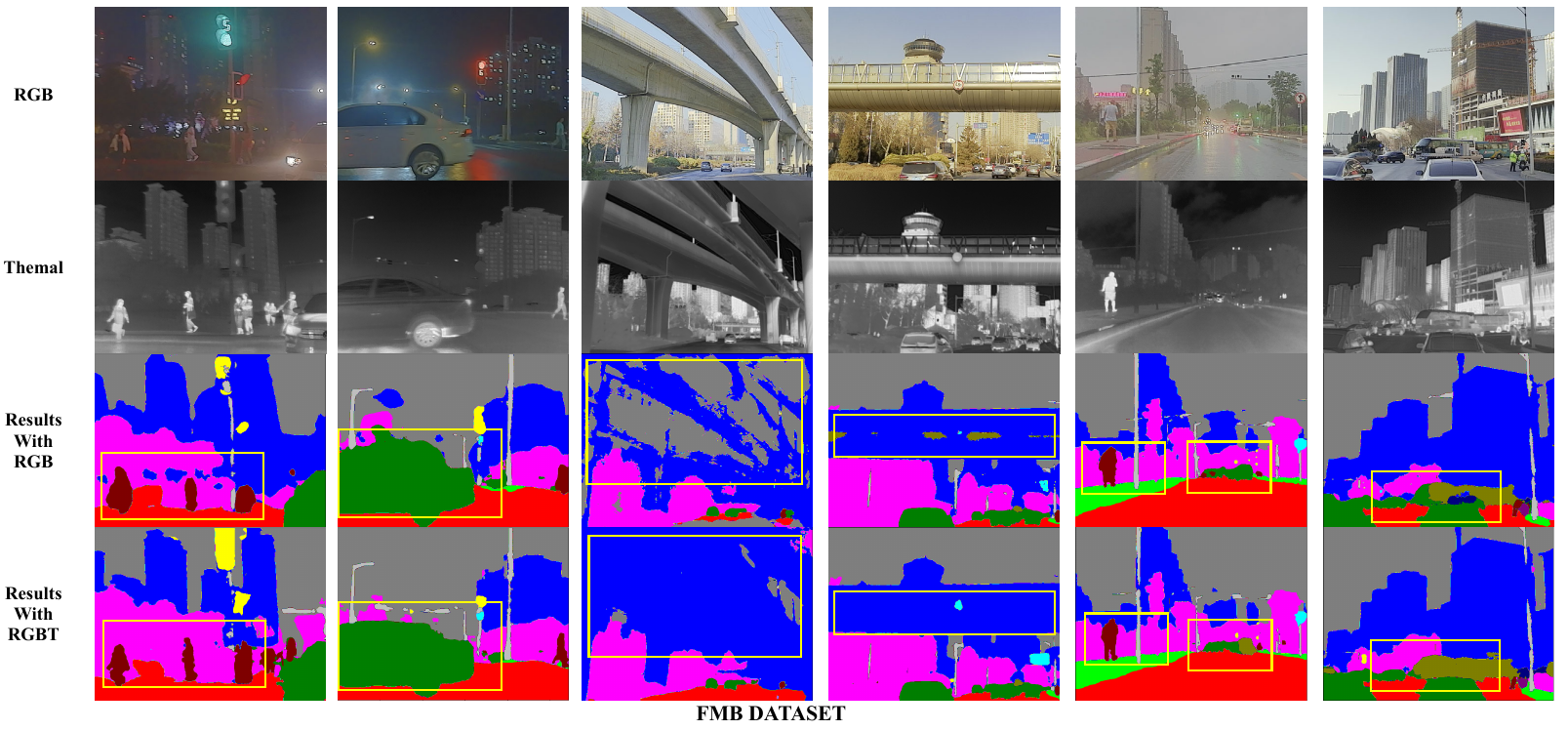}
\caption{Visualization on FMB dataset. This figure presents a comprehensive visualization of semantic segmentation results on the FMB dataset: Results with RGB and Results with RGB-T.}
\label{fig:seg_fmb}
\vspace{-10pt}
\end{figure*}

\textbf{2) Segmentation result visualization on FMB dataset}. The visualization in Figure \ref{fig:seg_fmb} compellingly illustrates the effectiveness of multimodal semantic segmentation using RGB and thermal (RGB-T) data on the FMB dataset. The comparative analysis of RGB-only versus RGB-T segmentation underscores the limitations of relying solely on visible light data, particularly under adverse lighting conditions. The enhanced segmentation accuracy achieved with RGB-T highlights the thermal modality's critical role in distinguishing and classifying various elements within urban scenes, reinforcing the necessity for incorporating multimodal data in segmentation tasks to tackle diverse environmental challenges. This analysis confirms the hypothesis that thermal data significantly boosts the segmentation capability, particularly in detecting living entities and differentiating them from inanimate backgrounds, thereby providing a more reliable and robust segmentation framework for real-world applications.

\begin{figure*}
\centering
\includegraphics[width=\linewidth]{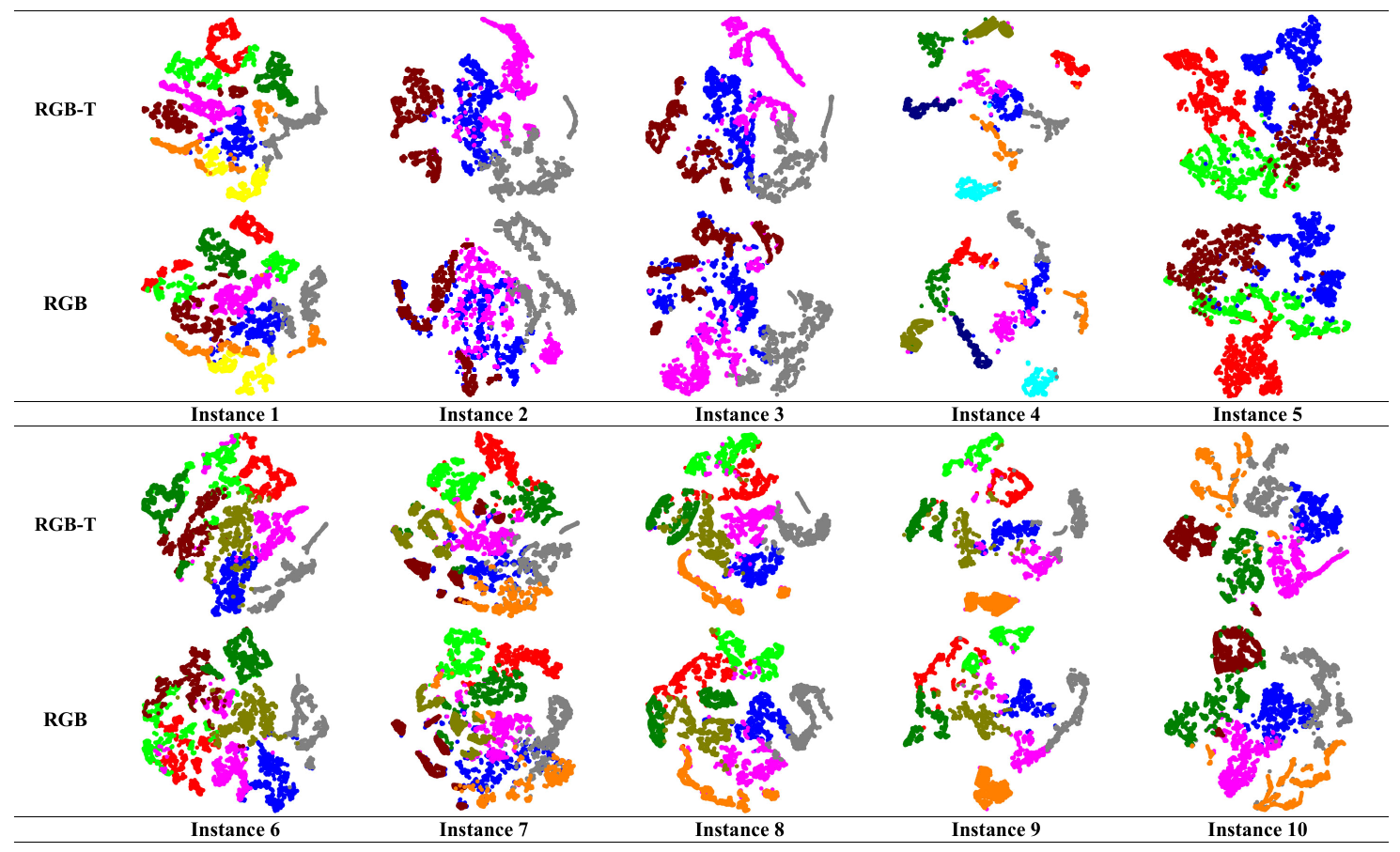}
\caption{t-SNE visualization on FMB dataset. The visualization comprises multiple panels, each line represents a different combination of modalities used for segmentation, labeled as RGB and RGBT.}
\label{fig:tsne}
\vspace{-10pt}
\end{figure*}

\textbf{3) t-SNE visualization on FMB dataset}. The t-SNE visualizations in Fig. \ref{fig:tsne} underscore the significant impact of integrating thermal imagery with RGB data on the feature separability and overall effectiveness of semantic segmentation models. The enhanced separation and definition of clusters with RGB-T data corroborate the hypothesis that thermal information aids in resolving ambiguities encountered with RGB-only data, especially in complex segmentation scenarios. This analysis not only highlights the value of multimodal approaches in improving semantic segmentation tasks but also emphasizes the need for models that can effectively leverage diverse data types to achieve more accurate and robust segmentation results. Such insights are critical for advancing the development of segmentation technologies for applications in areas such as autonomous driving, environmental monitoring, and urban planning, where accurate material and object differentiation are paramount.

\begin{figure*}
\centering
\includegraphics[width=\linewidth]{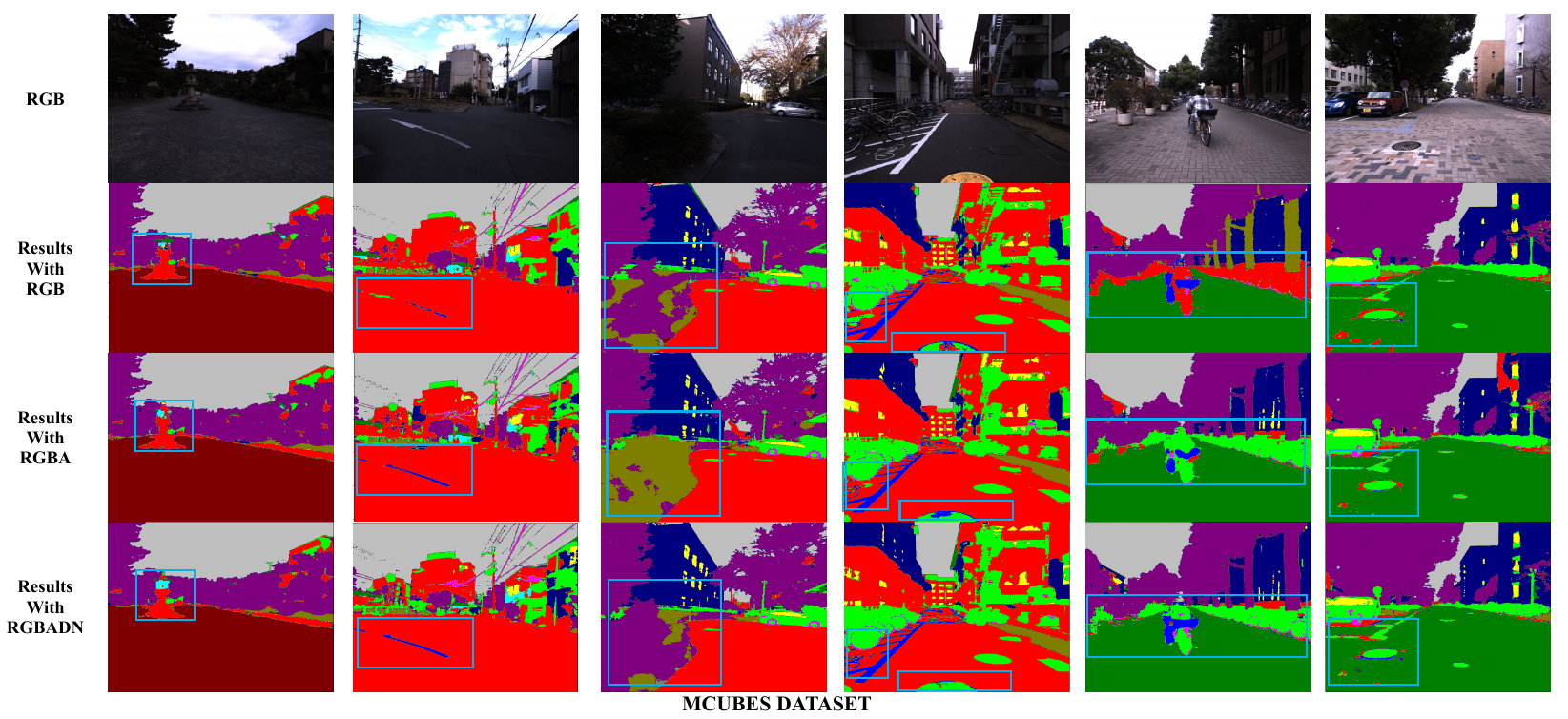}
\caption{Segmentation results visualization on Mcubes dataset. The figure provides a vivid visualization of semantic segmentation results on the Mcubes dataset, showcasing the effectiveness of different modalities: RGB, RGB-A, RGB-A-D, and RGB-A-D-N.}
\label{fig:seg_mcubes}
\vspace{-10pt}
\end{figure*}

\textbf{4) Segmentation result visualization on Mcubes dataset}. The segmentation visualizations in Fig. \ref{fig:seg_mcubes} underscore the incremental benefits of integrating multiple data modalities into semantic segmentation tasks on the Mcubes dataset. Each added modality—AoLP, DoLP, and NIR—contributes uniquely to the enhancement of the segmentation accuracy, improving specific challenges encountered with the RGB-only model. The results vividly demonstrate that while RGB data provides a foundational layer of visual information, the incorporation of polarization and thermal data crucially enriches the feature set available for segmentation, thereby enabling more precise and contextually aware delineations of urban scene elements. This multimodal approach illustrates the potential for such technologies to be applied in real-world scenarios where diverse environmental factors and varied object interactions complicate the accurate interpretation of urban spaces.

\section{Conclusion and Limitation}
\label{conclusion_limitation}
\textbf{1) Conclusion}. The proposed U3M makes a significant leap in multimodal semantic segmentation, featuring innovative modality integration and feature fusion techniques. It addresses modal bias by employing an unbiased multiscale modal fusion methodology that equitably treats all modalities, thereby reducing manual bias. This model utilizes multiscale fusion modules that combine convolutional and pooling strategies, effectively integrating modalities at various scales and enhancing adaptability across diverse environments. Extensive experiments on challenging datasets show U3M consistently surpasses existing models in both accuracy and robustness, proving its suitability for real-world applications such as autonomous driving and urban planning.

\textbf{2) Limitation and future work}. Future work could focus on optimizing the model’s architecture for greater efficiency. Additionally, integrating more varied modalities and extensive real-world testing could broaden its application scope, ensuring it meets the evolving demands of practical implementations in areas like autonomous driving and urban planning.

\bibliographystyle{elsarticle-num-names} 
\bibliography{ElsevierAbrv.bib}

\end{document}